\documentclass[sigconf,nonacm]{aamas}

\usepackage[textsize=tiny]{todonotes}

\usepackage{iftex}
\ifPDFTeX
  \usepackage[utf8]{inputenc}
  \usepackage[T1]{fontenc}
\fi
\usepackage{hyperref}       
\usepackage{url}            
\usepackage{booktabs}       
\usepackage{amsfonts}       
\usepackage{nicefrac}       
\usepackage{microtype}      
\usepackage{xcolor}         

\usepackage{amsmath,amsfonts,amsthm}
\ifPDFTeX
  \usepackage{bm}
\else
  \AtBeginDocument{\renewcommand{\boldsymbol}[1]{\symbfit{#1}}}
\fi
\usepackage{parskip}
\usepackage{textcomp}
\usepackage{natbib}
\usepackage{cleveref}
\usepackage{float}
\usepackage{subcaption}
\usepackage{wrapfig}

\usepackage{graphicx}
\graphicspath{ {./Figs/} }
\usepackage[export]{adjustbox}
\DeclareGraphicsExtensions{.pdf,.png,.jpg}
\usepackage{multirow} 
\usepackage{mathtools}
\usepackage{algorithmic}
\usepackage[ruled,vlined]{algorithm2e}
\usepackage{ulem}

\usepackage{balance} 

\setcopyright{none}
\acmBooktitle{Preprint}
\acmConference[Preprint]{Preprint}{}{}{}
\acmSubmissionID{}
\submissionType{}

\title[Smooth Joint Importance Weight Clipping for Off-Policy MARL]{Smooth Joint Importance Weight Clipping for Off-Policy Multi-Agent Reinforcement Learning}

\author{Yan Wang}
\affiliation{
  \institution{RMIT University}
  \city{Melbourne}
  \country{Australia}}
\email{s3646791@student.rmit.edu.au}

\author{Ke Deng}
\affiliation{
  \institution{RMIT University}
  \city{Melbourne}
  \country{Australia}}
\email{ke.deng@rmit.edu.au}

\author{Yongli Ren}
\affiliation{
  \institution{RMIT University}
  \city{Melbourne}
  \country{Australia}}
\email{yongli.ren@rmit.edu.au}

\begin{abstract}
Off-policy multi-agent reinforcement learning requires joint
importance ratios that multiply individual agents' ratios.
As team size grows, small typical joint ratios can cause
Joint Retrace to strongly attenuate multi-step corrections.
We propose Smooth Joint Importance Weight Clipping (SJIWC),
a bounded, monotone transformation with tunable coefficient
strength. An adaptive rule controls coefficient increases
relative to Joint Retrace. We establish the target-policy
fixed point, derive a sufficient condition for contraction,
and analyze evaluation and policy-improvement error
propagation. Across four SMAC tasks and ten paired seeds, SJIWC
improves aggregate normalized learning-curve AUC by $10.35$ percentage points and final-phase win rate by $8.70$ percentage points over Joint Retrace. Additional evaluations
show benefits on continuous-action tasks and when integrated
into existing MARL methods. 
\end{abstract}

\keywords{Multi-agent Reinforcement Learning, Off-Policy learning}

\newcommand{\BibTeX}{\rm B\kern-.05em{\sc i\kern-.025em b}\kern-.08em\TeX}

\begin{document}

\fancypagestyle{preprintstyle}{%
  \fancyhf{}%
  \fancyhead[L]{\small Preprint}%
  \fancyhead[R]{\small Wang et al.}%
  \fancyfoot[C]{\small\thepage}%
  \renewcommand{\headrulewidth}{0pt}%
  \renewcommand{\footrulewidth}{0pt}%
}
\pagestyle{preprintstyle}
\maketitle
\thispagestyle{preprintstyle}

\section{Introduction}

Off-policy learning improves sample efficiency by reusing
trajectories collected under earlier behavior policies.
Return-based methods combine this reuse with multi-step
TD corrections, allowing future rewards to inform current
value estimates. Retrace($\lambda$) clips importance ratios
to control large correction weights and guarantees convergence
under arbitrary target and behavior policies in the tabular
setting, subject to the standard coverage
condition~\cite{munos2016safe}.

Extending Retrace to cooperative multi-agent reinforcement
learning (MARL) introduces a challenge. For factorized
policies, the joint importance ratio multiplies individual
agents' ratios. Even modest per-agent policy mismatches
can produce increasingly small typical joint ratios as
the team grows, alongside rare large ratios. Although
importance correction supports multi-agent experience
replay~\cite{foerster2017stabilising}, this uneven distribution
can weaken multi-step learning. Joint Retrace retains
ratios below one as trace coefficients; multiplying these
coefficients across timesteps can strongly attenuate distant
TD corrections. Meanwhile, clipping all ratios above one
to the same coefficient removes distinctions among them.
The controlled analysis in
Appendix~\ref{sec:sjiwc-mechanism} illustrates the resulting
trace attenuation under fixed per-agent policy mismatch.

We propose \textit{Smooth Joint Importance Weight Clipping}
(SJIWC), a Retrace-inspired return-based method for off-policy
MARL. SJIWC transforms the joint ratio $\rho$ using
$1-\exp(-\alpha\rho)$, producing a bounded, monotone
coefficient that preserves distinctions among ratios above
one. The parameter $\alpha$ controls coefficient strength:
larger values retain more weight on future TD corrections,
but can also increase target variability. SJIWC therefore
provides tunable correction strength rather than eliminating
joint-ratio degeneration.

To reduce environment-specific tuning, we introduce
\textit{Soft Safe-Max}. This rule selects the largest $\alpha$
within a prescribed range whose normalized coefficient
increase over Joint Retrace remains below a predefined
threshold. The evaluation target uses a joint action sampled
from the factorized target policy for bootstrapping, avoiding
joint-action enumeration, while replayed behavior-policy
actions continue the multi-step trajectory.

We establish the target-policy value function as a fixed
point of the evaluation operator and derive a sufficient
condition for contraction relating trace coefficients to
target--behavior policy mismatch. Bounded coefficients alone
do not guarantee contraction. We also characterize the
propagation of evaluation and soft policy-improvement errors.

Experiments compare SJIWC with representative return-based
methods, examine adaptive $\alpha$, and evaluate continuous-action
tasks and integration into existing MARL methods.
Across four SMAC tasks and ten paired seeds, SJIWC improves aggregate
normalized learning-curve AUC by $10.35$ percentage points
and final-phase win rate by $8.70$ percentage points over
Joint Retrace. These results support regulating joint
correction coefficients to improve the use of multi-step
off-policy experience.

Our contributions are: (i) SJIWC and an adaptive rule for controlling joint correction strength relative to Joint Retrace. (ii) A target-policy fixed-point result, a sufficient contraction condition, and an error-propagation analysis for approximate evaluation and soft policy improvement. (iii) Controlled analysis of joint-ratio degeneration
    and trace attenuation, alongside evaluation on discrete-
    and continuous-action tasks and existing MARL methods.

\section{Problem Setting}

We model cooperative multi-agent tasks as a decentralized partially
observable Markov decision process (Dec-POMDP)
\citep{oliehoek2016concise}, defined by the tuple
$\langle \mathcal{N}, S, \{A^i\}_{i\in\mathcal{N}},
P, r, \{\Omega^i\}_{i\in\mathcal{N}}, O, \gamma, p_0 \rangle$.
Here, $\mathcal{N}=\{1,\ldots,N\}$ is the set of agents%
\footnote{Agents are indexed by superscripts throughout this paper.},
$S$ is the global state space, $A^i$ and $\Omega^i$ are the action
and observation spaces of agent $i$, respectively, $P$ is the
transition kernel, $r$ is the shared reward function, $O$ is the
observation model, $\gamma\in[0,1)$ is the discount factor, and
$p_0$ is the initial-state distribution.

At timestep $t$, each agent $i$ receives a local observation
$o_t^i\in\Omega^i$ and selects an action $a_t^i\in A^i$ based on
its local action--observation history
$\tau_t^i=(o_0^i,a_0^i,\ldots,a_{t-1}^i,o_t^i)$.
The resulting joint action
$\boldsymbol{a}_t=(a_t^1,\ldots,a_t^N)$ produces a shared reward
$r(s_t,\boldsymbol{a}_t)$, and the environment transitions according
to $P(s_{t+1}\mid s_t,\boldsymbol{a}_t)$.

Each agent follows a decentralized policy
$\pi^i(a^i\mid\tau^i;\theta^i)$ parameterized by $\theta^i$.
Assuming conditionally independent action selection, the joint
policy factorizes as
\[
\boldsymbol{\pi}(\boldsymbol{a}\mid\boldsymbol{\tau})
=
\prod_{i\in\mathcal{N}}\pi^i(a^i\mid\tau^i;\theta^i),
\]
where $\boldsymbol{\tau}=(\tau^1,\ldots,\tau^N)$.
The centralized action-value function is
\[
Q_{tot}^{\boldsymbol{\pi}}(s,\boldsymbol{\tau},\boldsymbol{a})
=
\mathbb{E}_{\boldsymbol{\pi},P,O}
\left[
\sum_{t=0}^{\infty}\gamma^t r(s_t,\boldsymbol{a}_t)
\;\middle|\;
s_0=s,\,
\boldsymbol{\tau}_0=\boldsymbol{\tau},\,
\boldsymbol{a}_0=\boldsymbol{a}
\right].
\]
The learning objective is to find decentralized policies that
maximize the expected discounted return:
\[
\max_{\boldsymbol{\pi}} J(\boldsymbol{\pi}),
\qquad
J(\boldsymbol{\pi})
=
\mathbb{E}_{p_0,\boldsymbol{\pi},P,O}
\left[
\sum_{t=0}^{\infty}\gamma^t r(s_t,\boldsymbol{a}_t)
\right].
\]
where $p_0$ denotes the initial-state distribution, with $s_0\sim p_0$.

Under centralized training with decentralized execution (CTDE),
we approximate the centralized action-value function using local
utilities $Q^i(\tau^i,a^i;\psi^i)$ and a mixing function $g_\phi$:
\begin{equation}
Q_{tot}(s,\boldsymbol{\tau},\boldsymbol{a};
\boldsymbol{\psi},\phi)
=
g_\phi\!\left(
s,\,
Q^1(\tau^1,a^1;\psi^1),\ldots,
Q^N(\tau^N,a^N;\psi^N)
\right),
\end{equation}
where $\boldsymbol{\psi}=(\psi^1,\ldots,\psi^N)$ and $\phi$
denote the utility and mixing-network parameters, respectively.
Following \citet{rashid2018QMIX}, we impose the monotonicity constraint
\(
\frac{\partial Q_{tot}}{\partial Q^i}\ge 0,
\ \forall i\in\mathcal{N}.
\)
Consequently, a joint action formed by independently maximizing
each local utility also maximizes the centralized value estimate:
\[
a^{i,*}\in\arg\max_{a^i\in A^i}Q^i(\tau^i,a^i)
\quad \forall i
\quad\Longrightarrow\quad
\boldsymbol{a}^*\in
\arg\max_{\boldsymbol{a}}Q_{tot}(s,\boldsymbol{\tau},\boldsymbol{a}).
\]
This property supports decentralized greedy action selection
without requiring access to the global state at execution time.

Within this framework, we study two problems in off-policy MARL:
\begin{itemize}
    \item \textit{Policy evaluation}: estimating
    $Q_{tot}^{\boldsymbol{\pi}}$ for decentralized target policies
    $\boldsymbol{\pi}$ using trajectories collected under
    decentralized behavior policies $\boldsymbol{\beta}$.

    \item \textit{Policy improvement}: updating the target policies
    using the estimated centralized action-value function while
    preserving decentralized action selection through the local
    utilities. We analyze approximate policy improvement under
    bounded evaluation and policy approximation errors.
\end{itemize}

\section{Related Work}

Centralized training with decentralized execution (CTDE) is a
widely adopted paradigm in cooperative multi-agent reinforcement
learning \citep{sunehag2018value,rashid2018QMIX}. It allows agents
to exploit global information during training while selecting
actions from local action--observation histories at execution time.
Within CTDE, value-based methods typically decompose centralized
action values into local utilities, imposing structural constraints
that support decentralized action selection
\citep{sunehag2018value,rashid2018QMIX,son2019qtran,
son2020qtran++,yang2020qatten,wang2020qplex,
Rashid2020Weighted,sun2021dfac,yao2021smix}.
Actor--critic methods optimize decentralized policies using
critic-based gradient estimates
\citep{foerster2018counterfactual,lowe2017multi},
and some also decompose centralized critics into agent-specific
components \citep{wang2020dop,peng2021facmac,su2021value}.
Many methods in both categories reuse experience through
off-policy learning. Among them, DOP and SMIX($\lambda$)
are particularly relevant to our work because they explicitly
construct multi-step off-policy targets for centralized value
learning.

DOP \citep{wang2020dop} combines decomposed centralized critics
with off-policy multi-agent policy gradients, enabling tractable
tree-backup for discrete actions without joint-action enumeration.
However, products of target-policy action probabilities can
attenuate multi-step contributions even under close target and
behavior policies, with multiplication across agents further
shortening the backup horizon. SMIX($\lambda$)
\citep{yao2021smix} uses multi-step $\lambda$-returns within
a QMIX-style architecture, setting importance-sampling coefficients
to one. This avoids joint-ratio products but leaves policy mismatch
uncorrected. It retains recent experience to keep behavior policies
close to the current policy and bounds the discrepancy from
off-policy Q($\lambda$) by target--behavior policy divergence,
characterizing the error from omitting importance weights.

Unlike DOP, our SJIWC weights corrections using target-to-behavior
policy ratios rather than target-policy probabilities alone.
Unlike SMIX($\lambda$), it retains explicit information about
policy mismatch, while its bounded transformation limits the
magnitude of correction weights. We next review the single-agent
return-based framework underlying SJIWC.

\section{Single-Agent Return-based Off-policy Learning Methods}
\label{sec:ROL}

Classical return-based off-policy methods were primarily
developed for single-agent reinforcement learning. We review
this framework as the foundation for our multi-agent formulation. Consider a target policy $\pi$ and a behavior policy $\beta$ in a single-agent Markov decision process. Off-policy policy evaluation estimates $Q^\pi$ using trajectories generated by $\beta$. 

A common strategy accounts for the mismatch between target and
behavior policies through probabilistic weighting
\citep{8910593}. Consider trajectories
$s_0=s,a_0=a,r_0,s_1,a_1,r_1,\ldots$ generated under the
behavior policy $\beta$, where $a_t\sim\beta(\cdot\mid s_t)$
for $t\ge 1$, $r_t=r(s_t,a_t)$, and
$s_{t+1}\sim P(\cdot\mid s_t,a_t)$.
Following \citet{munos2016safe}, a unified return-based operator
$\mathcal{R}$ can be written as:
\begin{equation}\label{eq:first}
\mathcal{R}Q(s,a):=Q(s,a)+\mathbb{E}_{\mu}\Big[\sum_{t\geq0}\gamma^{t}\eta_t\big(r_{t}+\gamma\mathbb{E}_{\pi}Q(s_{t+1},\cdot)-Q(s_{t},a_{t})\big)\Big]
\end{equation}

\textbf{Importance sampling (IS) \citep{kahn1951estimation}:}\\ Featured by $\eta_t=\prod_{j=1}^{t} \lambda\frac{\pi(a_{j}|s_{j})}{\beta(a_{j}|s_{j})}$, IS is a fundamental technique for correcting off-policy bias by weighting off-policy returns with the probability ratio of the target policy $\pi$ to the behavior policy $\beta$. However, in multi-step IS, this method is prone to high variance because its estimates involve a cumulative product of importance ratios. If even one action in the trajectory be significantly more likely under $\pi$ than $\mu$ (i.e., $\eta_t \gg 1$), the product can grow enormously, resulting in unstable estimates and an explosion of variance.

\textbf{Truncated Importance Sampling (TIS) \citep{ionides2008a}:} \\ 
Featured by $\eta_t=\lambda^t\min(\zeta,\prod_{j=1}^{t}\frac{\pi(a_{j}|s_{j})}{\beta(a_{j}|s_{j})})$, TIS is a variant of IS designed to mitigate the instability arising from high-variance importance weights when the behavior policy $\beta$ poorly matches the target policy $\pi$. TIS achieves this stabilization in policy evaluation by truncating extreme importance weights at a maximum threshold $\zeta$. This approach effectively introduces a small bias in exchange for a substantial reduction in variance.

\textbf{Tree-Backup($\lambda$) (TB($\lambda$)) \citep{Precup2000E}:}\\
Featured by $\eta_t=\prod_{j=1}^{t}\lambda \pi(a_j|s_j)$,
TB($\lambda$) enables off-policy learning without explicit importance sampling by weighting returns according to the target-policy probabilities.
However, when the target policy is greedy and the behavior policy takes exploratory actions, TB($\lambda$) cuts the eligibility trace, preventing learning from full returns.
This can also make TB($\lambda$) inefficient in near-on-policy settings, where unnecessary trace truncation limits long-horizon credit assignment.

\textbf{Off-policy Q$^{\pi}(\lambda)$ and Q$^{*}(\lambda)$ \citep{Harutyunyan2016Q}:}\\
Featured by $\eta_t=\lambda^t$,
this method avoids explicit importance ratios by using a Q-function baseline for off-policy correction, thereby reducing the high variance caused by cumulative IS products.
It includes $Q^{\pi}(\lambda)$ for policy evaluation and $Q^{*}(\lambda)$ for control, with convergence guaranteed under policy-closeness conditions such as $\lambda < \frac{1-\gamma}{\gamma\epsilon}$, where $\epsilon=\max_s\|\pi(\cdot|s)-\beta(\cdot|s)\|_1$.
For control, $Q^{*}(\lambda)$ converges to $Q^*$ when $\lambda<\frac{1-\gamma}{2\gamma}$, but the method may diverge when the target and behavior policies differ substantially.

\textbf{Retrace($\lambda$) \citep{munos2016safe}:} \\ 
Featured by $\eta_t=\prod_{j=1}^{t}\lambda\operatorname*{min}(1,\frac{\pi(a_{j}|s_{j})}{\beta(a_{j}|s_{j})})$, Retrace($\lambda$), unlike traditional IS methods, clips the importance ratio at 1 to prevent high variance caused by large correction factor. Specifically, when the target policy $\pi(a_j|s_j)$ is less than or equal to the behavior policy $\beta(a_j|s_j)$, the importance ratio is bounded above by 1. In this case, the full correction is applied, which down-weights the update since the action was less probable under the target policy. This results in a conservative and stable update. Conversely, when $\pi(a_j|s_j)$ is greater than $\beta(a_j|s_j)$, Retrace($\lambda$) truncates the ratio to 1. It avoids any amplification of the update weight even if the target policy assigned higher probability to that action. This treatment effectively assumes that such transitions were generated on-policy. It has been shown that Retrace($\lambda$) is guaranteed to converge under arbitrary behavior policies and can efficiently learn from full returns when the target and behavior policies are sufficiently close.

\textbf{Tree-Backup Q($\sigma$) (TBQ($\sigma$)) \citep{shi2019tbq}:} \\
Featured by $\eta_t=\prod_{j=1}^{t}\lambda[\sigma+(1-\sigma)\pi(a_j|s_j)]$, TBQ($\sigma$) unifies TB($\lambda$) and Naive Q($\lambda$) through a mixing parameter $\sigma\in[0,1]$, where $\sigma=0$ recovers TB($\lambda$) and $\sigma=1$ recovers Naive Q($\lambda$). By varying $\sigma$, the method interpolates between aggressively truncating traces after exploratory actions and retaining traces without probabilistic truncation. This hybrid design improves trace utilization while maintaining convergence control through the adjustable parameter $\sigma$.

\textbf{Recency-Bounded Importance Sampling (RBIS)
\citep{daley2023trajectory}:} \\
With $\eta_t=\min(\lambda^t,\eta_{t-1}
\frac{\pi(a_t|s_t)}{\beta(a_t|s_t)})$, RBIS uses accumulated
trajectory weights rather than clipping each ratio independently.
A large ratio can therefore increase a previously reduced trace,
up to the bound $\lambda^t$, retaining longer-horizon corrections
while controlling weight magnitude.

\textbf{Summary.} We focus on Retrace($\lambda$) as the foundation of our approach because it provides a strong combination of theoretical safety and practical efficiency for off-policy learning. In particular, Retrace($\lambda$) is guaranteed to converge under arbitrary target and behavior policies, making it well-suited for settings with significant policy mismatch, which is common in MARL. While Retrace introduces bias through truncated importance weighting, this bias is controlled and enables a favorable bias--variance trade-off. Moreover, it effectively leverages multi-step returns when the target and behavior policies are close.

However, directly applying Retrace
to joint actions introduces a challenge in cooperative MARL:
the joint importance ratio multiplies the policy ratios of
all agents. Consequently, even modest per-agent policy
mismatches can produce increasingly small typical joint
ratios as the team grows. Retrace retains these small ratios
as trace coefficients, and multiplying the coefficients
across timesteps can strongly attenuate distant TD corrections.

Appendix~F examines this mechanism in a controlled setting
with fixed policies. The analysis shows that typical joint
ratios shrink with increasing team size, despite their
population mean remaining one, and that Joint Retrace
retains progressively less weight on future TD corrections.
These findings identify a potential limitation in multi-step
learning efficiency rather than a failure of Retrace's
convergence guarantees. They motivate SJIWC, introduced next,
which uses a bounded smooth transformation with tunable
strength to regulate the trade-off between retaining
multi-step corrections and controlling target variability.

\section{Smooth Joint Importance Weight Clipping (SJIWC)}\label{sec:SJIWC}

We now extend the single-agent framework to cooperative MARL.
Unlike the fully observable setting in Section~\ref{sec:ROL},
each agent $i$ at timestep $t$ conditions its policy on its local history $\tau^i_t$.
We therefore use $Q_{tot}(s,\boldsymbol{\tau},\boldsymbol{a})$
for the centralized action-value function, where $s$ is the
global state, $\boldsymbol{\tau}$ is the joint action--observation history, and $\boldsymbol{a}$ is the joint action. 

In the MARL setting, consider trajectories
\(
(s_0,\boldsymbol{\tau}_0,\boldsymbol{a}_0,r_0),\
(s_1,\boldsymbol{\tau}_1,\boldsymbol{a}_1,r_1),\ \ldots.
\)
For $t\ge 1$, joint actions are sampled from
$\boldsymbol{\beta}(\cdot\mid\boldsymbol{\tau}_t)$.
At each timestep, $r_t=r(s_t,\boldsymbol{a}_t)$ and
$s_{t+1}\sim P(\cdot\mid s_t,\boldsymbol{a}_t)$.
Each local history is updated by appending the agent's action
and next observation. 

To avoid enumerating the joint action space, we approximate the
target-policy expectation by sampling one joint action from the
factorized target policy. The replayed action
$\boldsymbol{a}_{t+1}\sim
\boldsymbol{\beta}(\cdot\mid\boldsymbol{\tau}_{t+1})$
continues the off-policy trajectory, whereas an independent action
$\widetilde{\boldsymbol{a}}_{t+1}\sim
\boldsymbol{\pi}(\cdot\mid\boldsymbol{\tau}_{t+1})$
is used for bootstrapping. Because $\boldsymbol{\pi}$ factorizes
across agents, this target joint action can be sampled without
enumerating the joint action space.

The resulting sampled target-policy operator is
\begin{align}
&(\mathcal{R}^{\boldsymbol{\pi}}Q_{tot})
(s,\boldsymbol{\tau},\boldsymbol{a})
=
Q_{tot}(s,\boldsymbol{\tau},\boldsymbol{a})
\nonumber\\
&\quad+
\mathbb{E}_{\boldsymbol{\beta},P,O,\boldsymbol{\pi}}
\left[
\sum_{t\geq0}
\gamma^t\eta_t^{\mathrm{joint}}
\delta_t^{\boldsymbol{\pi}}
\,\middle|\,
s_0=s,\boldsymbol{\tau}_0=\boldsymbol{\tau},
\boldsymbol{a}_0=\boldsymbol{a}
\right],
\label{eq:operator}
\end{align}
where
\(
\delta_t^{\boldsymbol{\pi}}
=r_t+
\gamma Q_{tot}
(s_{t+1},\boldsymbol{\tau}_{t+1},
 \widetilde{\boldsymbol{a}}_{t+1})
\nonumber-
Q_{tot}(s_t,\boldsymbol{\tau}_t,\boldsymbol{a}_t),
\label{eq:sampled_td}
\)
and
$\widetilde{\boldsymbol{a}}_{t+1}
\sim\boldsymbol{\pi}
(\cdot\mid\boldsymbol{\tau}_{t+1})$.
The cumulative trace coefficients are
\[
\eta_0^{\mathrm{joint}}=1,
\qquad
\eta_t^{\mathrm{joint}}
=
\prod_{j=1}^{t}\lambda\xi_j^{\mathrm{joint}},
\]
where $\xi_j^{\mathrm{joint}}$ is computed from the
target-to-behavior ratio of the replayed action
$\boldsymbol{a}_j\sim\boldsymbol{\beta}$.

Let $c_t=\lambda\xi_t^{\mathrm{joint}}$. Isolating the
first target-policy TD error gives the recursive form
\begin{align}
&(\mathcal{R}^{\boldsymbol{\pi}}Q_{tot})
(s_t,\boldsymbol{\tau}_t,\boldsymbol{a}_t)
=
\mathbb{E}_{P,O,\boldsymbol{\beta},\boldsymbol{\pi}}
\Big[
r_t+
\gamma Q_{tot}
(s_{t+1},\boldsymbol{\tau}_{t+1},
 \widetilde{\boldsymbol{a}}_{t+1})
\nonumber\\
&\quad+
\gamma c_{t+1}
\big(
(\mathcal{R}^{\boldsymbol{\pi}}Q_{tot})
(s_{t+1},\boldsymbol{\tau}_{t+1},
 \boldsymbol{a}_{t+1})
-
Q_{tot}
(s_{t+1},\boldsymbol{\tau}_{t+1},
 \boldsymbol{a}_{t+1})
\big)
\Big],
\label{eq:recursive}
\end{align}
where
$\boldsymbol{a}_{t+1}\sim\boldsymbol{\beta}$ continues the replayed
trajectory and
$\widetilde{\boldsymbol{a}}_{t+1}\sim\boldsymbol{\pi}$ provides the
target-policy bootstrap. Thus, only one additional factorized joint
action must be sampled from the target policy.

Here, \(\xi_j^{\mathrm{joint}}\) is the one-step correction coefficient at timestep \(j\), whereas \(\eta_t^{\mathrm{joint}}\) is the cumulative trace coefficient applied to the TD error at timestep \(t\), obtained by multiplying all preceding one-step coefficients. In the recursive form, the continuation from timestep \(t\) to \(t+1\) therefore requires only the next coefficient \(\lambda\xi_{t+1}^{\mathrm{joint}}\); the remaining coefficients are incorporated recursively in \((\mathcal{R}Q_{\mathrm{tot}})(s_{t+1},\boldsymbol{\tau}_{t+1},\boldsymbol{a}_{t+1})\). Thus, Equation \ref{eq:recursive} is algebraically equivalent to the forward-view expression in Equation \ref{eq:operator}. It also permits an \(O(T)\) backward computation over a trajectory by reusing accumulated future corrections, rather than repeatedly computing overlapping TD-error sums and their cumulative coefficient products.

We define the joint importance weight using a smooth clipping function:
\begin{equation}\label{eq:smooth}
    \xi^{\mathrm{joint}}_t = 
        1-\exp\left(
-\alpha\prod_{i=1}^{N}
\frac{\pi^i(a^i_t|\tau^i_t)}
{\beta^i(a^i_t|\tau^i_t)}
\right), \quad\quad \alpha\geq 1 
\end{equation}
The smooth clipping function is naturally bounded. Since the joint importance ratio is non-negative, we have $0 \leq \xi^{\mathrm{joint}}_t < 1$. This transformation is monotone in the joint importance ratio, ensuring that relative ordering among samples is preserved, which is not guaranteed under hard clipping.

\subsection{Advantage over Retrace(\texorpdfstring{$\lambda$}{lambda})-style Joint Importance Weight Clipping} It has been shown that Retrace($\lambda$) is guaranteed to converge under arbitrary behavior policies and can efficiently learn from full returns when the target and behavior policies are sufficiently close. By adapting Retrace($\lambda$) in MARL setting, we can have an alternative choice which is hard clipping:
\begin{equation*}
\xi^{\mathrm{joint}}_t
=
\min\left(
1,
\prod_{i=1}^{N}
\frac{\pi^i(a^i_t|\tau^i_t)}
{\beta^i(a^i_t|\tau^i_t)}
\right).
\end{equation*}

\begin{figure}[htbp]
  \centering
  \includegraphics[width=0.30\textwidth]{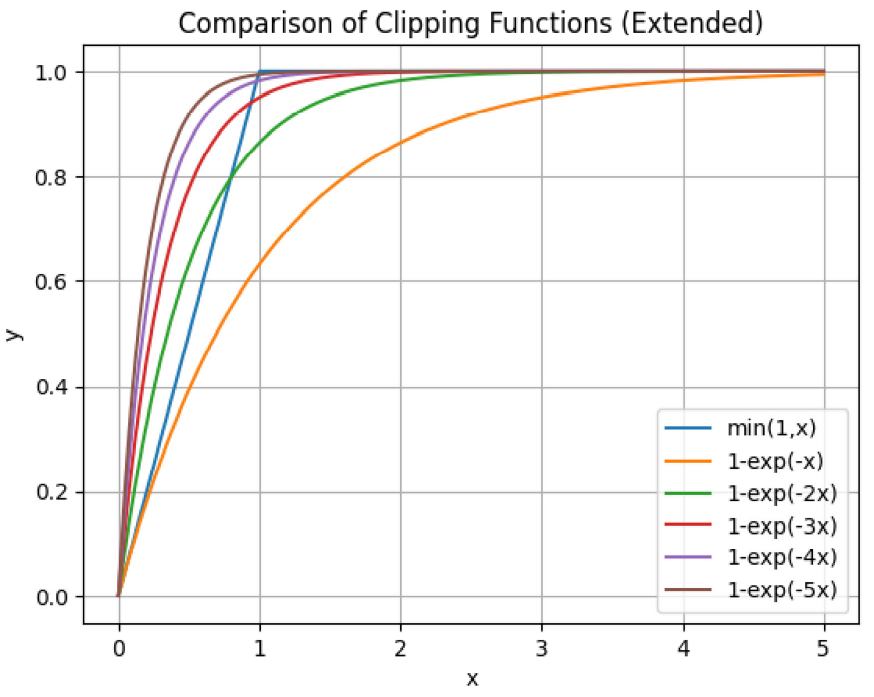}
  \caption{$y$-axis is $\xi^{\mathrm{joint}}_t$ and $x$-axis
    $\prod_{i=1}^{N} \frac{\pi^i(a^i_t|\tau^i_t)}{\beta^i(a^i_t|\tau^i_t)}$.
    The blue line is Retrace($\lambda$) while other lines are SJIWC
    at different $\alpha$ settings.}
  \label{fig:comparison}
\end{figure}

Compared to Retrace($\lambda$)-style weight clipping, the smooth clipping function preserves the relative ordering of joint importance ratios as illustrated in \cref{fig:comparison}. 

If $x_1>x_2$, then $f(x_1)>f(x_2)$. This property is particularly useful when the joint importance ratio is larger than one. In contrast, hard clipping maps all ratios larger than one to the same value: $\min(1,x)=1, \forall x\geq 1$, and therefore loses the relative differences among high-ratio samples.

The smooth transformation balances off-policy attenuation and
multi-step signal preservation. For small $x$,
\[
1-\exp(-\alpha x)=\alpha x+O(x^2).
\]
Thus, $\alpha=1$ approximately preserves small ratios, whereas
$\alpha>1$ increases their coefficients. For every $x>0$, increasing
$\alpha$ increases the transformed coefficient, allowing learning
signals to propagate over longer horizons but also giving off-policy
samples greater influence and potentially increasing variance. Larger
$\alpha$ also causes the transformation to saturate more quickly,
reducing discrimination among moderate and large ratios. Conversely,
smaller $\alpha$ provides stronger attenuation and greater variance
control, but may shorten the effective backup horizon. For any finite
$\alpha$, the transformation remains bounded and strictly monotone,
preserving the ordering of joint importance ratios unlike hard
clipping.

\subsection{Adaptive Selection of \texorpdfstring{$\alpha$}{alpha}}

The parameter $\alpha$ controls how the joint importance ratio at each
timestep is transformed into a bounded coefficient by
\cref{eq:smooth}. For the same joint ratio, a larger $\alpha$ produces a larger coefficient. Since these coefficients are multiplied across timesteps in Equation~(4), increasing $\alpha$ generally preserves more of the multi-step learning signal. However, it also increases the influence of off-policy samples and may reduce learning stability.

To reduce environment-specific tuning, we introduce \emph{Soft Safe-Max}. Its basic idea is to choose the largest $\alpha$ while limiting how much the resulting coefficients can exceed the corresponding Retrace coefficients. For episode $b$, let $\mathcal{T}_b$ denote its valid transitions and let $\rho_{b,t}$ be the joint importance ratio at transition $t$. We define
\begin{equation}
E_b(\alpha)
=
\frac{
\sum_{t\in\mathcal{T}_b}
\left[
1-\exp(-\alpha\rho_{b,t})
-\min(1,\rho_{b,t})
\right]_+
}{
\sum_{t\in\mathcal{T}_b}\min(1,\rho_{b,t})+\varepsilon
},
\label{eq:soft_safe_excess}
\end{equation}
where $[x]_+=\max(x,0)$ and $\varepsilon>0$ ensures numerical stability. The numerator measures the total amount by which the SJIWC coefficients exceed the Retrace coefficients. The positive-part operator ensures that smaller coefficients at some transitions cannot offset larger coefficients at others. The denominator normalizes this excess by the total Retrace coefficient weight, making the threshold comparable across episodes of different lengths and ratio distributions.

We then select
\begin{equation}
\alpha_b
=
\max
\left\{
\alpha\in[1,\alpha_{\max}]
\mid
E_b(\alpha)\leq\epsilon_{\mathrm{safe}}
\right\}.
\label{eq:soft_safe_alpha}
\end{equation}
Thus, Soft Safe-Max selects the largest value of \(\alpha\) for which the normalized increase of the SJIWC coefficients over the Retrace coefficients does not exceed the predefined threshold \(\epsilon_{\mathrm{safe}}\). At $\alpha=1$, we have $1-\exp(-\rho)\leq\min(1,\rho)$ for every $\rho\geq0$, and hence $E_b(1)=0$. A feasible value therefore always exists. Moreover, because $E_b(\alpha)$ is non-decreasing in $\alpha$, the largest feasible value can be efficiently approximated by bisection.

Soft Safe-Max adapts $\alpha$ to the policy mismatch observed in each
sampled episode. It selects a larger $\alpha$ when stronger trace
coefficients can be used safely and reduces $\alpha$ when they would
deviate excessively from Retrace. Soft Safe-Max selects $\alpha$ by substituting the joint importance ratios from the sampled episode into \cref{eq:soft_safe_excess}. These
ratios have already been computed for the SJIWC target, so the
selection requires only a small additional calculation, without
collecting new trajectories or training an auxiliary model. This provides
data-dependent control without task-specific tuning; we use the same
$\alpha_{\max}=2$ and $\epsilon_{\mathrm{safe}}=0.01$ in all
environments.

\section{Policy Evaluation and Improvement}\label{sec:pevaluation}
The SJIWC target for $Q_{\mathrm{tot}}$, computed using the recursive
operator in \cref{eq:recursive}, is used to update the centralized
action-value function during policy evaluation. The resulting
individual action-value estimates then induce updated decentralized
Boltzmann policies for policy improvement. The complete procedure is below and summarized in the pseudocode provided in \cref{app:D}.

\textbf{Evaluation:}
For each sampled trajectory segment, we compute the target backward:
\begin{align}
y_{tot,t}
={}&r_t+\gamma(1-d_t)
\Big[
Q^-_{tot}
(s_{t+1},\boldsymbol{\tau}_{t+1},
 \widetilde{\boldsymbol{a}}_{t+1})
\nonumber\\
&\qquad+
c_{t+1}
\big(
y_{tot,t+1}
-
Q^-_{tot}
(s_{t+1},\boldsymbol{\tau}_{t+1},
 \boldsymbol{a}_{t+1})
\big)
\Big],
\label{eq:sjiwc_target}
\end{align}
where $d_t$ is the termination indicator,
$c_{t+1}=\lambda\xi_{t+1}^{\mathrm{joint}}$,
$\boldsymbol{a}_{t+1}$ is the replayed behavior action, and
\(
\widetilde{\boldsymbol{a}}_{t+1}
\sim
\boldsymbol{\pi}
(\cdot\mid\boldsymbol{\tau}_{t+1})
\)
is independently sampled from the current factorized target policy.
Here, $Q^-_{tot}$ denotes the target critic.

The critic parameters are updated by minimizing
\[
\mathcal{L}(\boldsymbol{\psi},\phi)
=
\mathbb{E}_{B}
\left[
\left(
y_{tot,t}
-
Q_{tot}
(s_t,\boldsymbol{\tau}_t,\boldsymbol{a}_t;
 \boldsymbol{\psi},\phi)
\right)^2
\right].
\]

\begin{theorem}[Fixed point and conditional contraction]
\label{thm:contraction}
Assume bounded rewards, finite joint action spaces,
$\gamma\in[0,1)$, and fixed target and behavior policies satisfying
the coverage condition. Let
\[
c(\boldsymbol{\tau},\boldsymbol{a})
=
\lambda\xi^{\mathrm{joint}}
(\boldsymbol{\tau},\boldsymbol{a}),
\qquad
c_{\max}
=
\sup_{\boldsymbol{\tau},\boldsymbol{a}}
c(\boldsymbol{\tau},\boldsymbol{a}),
\]
and define
\[
d_{\max}
=
\sup_{\boldsymbol{\tau}}
\sum_{\boldsymbol{a}}
\left|
\boldsymbol{\pi}(\boldsymbol{a}\mid\boldsymbol{\tau})
-
\boldsymbol{\beta}(\boldsymbol{a}\mid\boldsymbol{\tau})
c(\boldsymbol{\tau},\boldsymbol{a})
\right|.
\]
If
\(
\kappa
=
\frac{\gamma d_{\max}}
     {1-\gamma c_{\max}}
<1,
\)
then $\mathcal{R}^{\boldsymbol{\pi}}$ is a
$\kappa$-contraction under the supremum norm. Its unique fixed point
is $Q_{tot}^{\boldsymbol{\pi}}$.
\end{theorem}

The theorem gives an explicit sufficient condition connecting the
trace coefficients with the target--behavior policy mismatch. Unlike
standard Retrace coefficients, the SJIWC coefficient can exceed the
raw importance ratio when $\alpha>1$ and the ratio is small.
Consequently, contraction is conditional rather than guaranteed
solely by boundedness of the coefficients. The proof is provided in
\cref{app:proof_contraction}.

\textbf{Improvement:}
Value-based MARL methods, such as VDN \citep{sunehag2018value}, QMIX
\citep{rashid2018QMIX}, QTRAN \citep{son2019qtran,son2020qtran++},
MAVEN \citep{mahajan2019maven}, Qatten \citep{yang2020qatten},
QPLEX \citep{wang2020qplex}, WQMIX \citep{Rashid2020Weighted}, and
SMIX($\lambda$) \citep{yao2021smix}, commonly perform policy
improvement through greedy action selection. Under monotonic value
decomposition, maximizing each local utility produces a joint action
that maximizes the centralized value function:
\[
a^{i,*}\in\arg\max_{a^i}Q_k^i(\tau^i,a^i),
\qquad
\boldsymbol{a}^*
\in\arg\max_{\boldsymbol{u}}
Q_{k,\mathrm{tot}}(s,\boldsymbol{\tau},\boldsymbol{u}).
\]
The resulting deterministic policy assigns probability one to the
greedy action and zero to all other actions.

In our off-policy setting, the current policy is the target policy
$\boldsymbol{\pi}_k$, whereas a trajectory stored in the replay buffer
was generated by an earlier policy, whose recorded action
probabilities define the behavior policy $\boldsymbol{\beta}$. The
importance ratios are well defined only under the standard coverage
condition
\[
\boldsymbol{\pi}_k(\boldsymbol{a}\mid\boldsymbol{\tau})>0
\quad\Longrightarrow\quad
\boldsymbol{\beta}(\boldsymbol{a}\mid\boldsymbol{\tau})>0.
\]
A deterministic behavior policy may violate this condition after the
target policy changes, because it assigns zero probability to every
non-greedy action. It also provides no explicit exploration during
data collection. We therefore use Boltzmann policies for both policy
improvement and trajectory collection.

Let $\{Q_k\}_{k\geq 0}$ denote the sequence of centralized
action-value functions generated by
\(
Q_{k+1}=\mathcal{R}^{\boldsymbol{\pi}_k}Q_k,
\)
where $\mathcal{R}^{\boldsymbol{\pi}_k}$ is the SJIWC
policy-evaluation operator associated with the current joint target
policy $\boldsymbol{\pi}_k$. Each agent's updated policy is
\[
\pi_k^i(a^i\mid\tau^i)
=
\frac{\exp\!\left(Q_k^i(\tau^i,a^i)/\rho_k\right)}
{\sum_{\hat a^i\in\mathcal{A}^i}
 \exp\!\left(Q_k^i(\tau^i,\hat a^i)/\rho_k\right)},
\qquad \rho_k>0,
\]
and the joint policy factorizes as
\(
\boldsymbol{\pi}_k(\boldsymbol{a}\mid\boldsymbol{\tau})
=
\prod_{i=1}^{N}\pi_k^i(a^i\mid\tau^i).
\)
For every finite positive temperature, each available local action,
and hence each available joint action, receives positive probability.
When $\boldsymbol{\pi}_k$ is used to collect trajectories, its action
probabilities are stored and subsequently constitute the behavior
policy probabilities used in the importance ratios. This maintains
the required support while allowing the target policy to change
across learning iterations.

The temperature is gradually reduced, with $\rho_k\to 0$, so that
$\boldsymbol{\pi}_k$ becomes increasingly concentrated on greedy
actions. Thus, Boltzmann improvement provides exploration and full
support at every finite iteration while approaching greedy action
selection asymptotically. Moreover, unlike a hard maximization rule,
it does not base action selection exclusively on the largest
estimated Q-value. Prior work has shown that related softmax-based
operators can reduce sensitivity to max-induced overestimation in
both single-agent
\citep{song2019revisiting,pan2019reinforcement,pan2020softmax}
and multi-agent settings \citep{pan2021regularized}.

\begin{theorem}[Error propagation under approximate SJIWC evaluation]
Assume finite joint action spaces, bounded rewards, and $\gamma \in [0,1)$.
Let $\{Q_k\}_{k\ge 0}$ be generated by
\(
Q_{k+1}=\mathcal{R}^{\pi_k}Q_k,
\)
where $\mathcal{R}^{\pi_k}$ is the SJIWC evaluation operator associated with policy $\pi_k$.
Let $T$ denote the optimal Bellman operator and $T^{\pi_k}$ the Bellman operator under $\pi_k$.
Assume that
\[
\|\mathcal{R}^{\pi_k}Q_k - T^{\pi_k}Q_k\|_\infty
\le \epsilon^{\mathrm{eval}}_k,
\]
and that $\pi_k$ is approximately greedy with respect to $Q_k$, i.e.,
\[
\|T^{\pi_k}Q_k - TQ_k\|_\infty
\le \epsilon^{\mathrm{soft}}_k .
\]
Define $\epsilon_k=\epsilon^{\mathrm{eval}}_k+\epsilon^{\mathrm{soft}}_k$. Then
\[
\|Q_{k+1}-Q^*_{tot}\|_\infty
\le
\gamma\|Q_k-Q^*_{tot}\|_\infty+\epsilon_k .
\]
Consequently, if $\epsilon_k\le \bar{\epsilon}$ for all $k$, then
\[
\limsup_{k\to\infty}\|Q_k-Q^*_{tot}\|_\infty
\le
\frac{\bar{\epsilon}}{1-\gamma}.
\]
If $\epsilon_k\to 0$, then $Q_k\to Q^*_{tot}$.

\label{theorem:two}
\end{theorem}

This result characterizes how evaluation and soft-improvement errors
propagate when SJIWC is used within approximate value iteration. It
does not independently establish that these errors vanish; their
magnitude depends on the SJIWC evaluation operator, function
approximation, and the Boltzmann temperature schedule. The proof of \cref{theorem:two} can be found in \cref{app:proof3}.

\section{Experiments}

We evaluate SJIWC through four main studies: comparison with
representative return-based off-policy methods, a controlled statistical
comparison with Retrace, sensitivity and adaptive selection of $\alpha$,
and extension to continuous-action tasks. Additional experiments in the
appendix examine SJIWC as an augmentation to existing MARL methods.
Experiments were conducted on a workstation with a 32-core AMD Ryzen
Threadripper PRO 7975WX processor, 128\,GB RAM, and an NVIDIA RTX 4080
GPU with 16\,GB VRAM.

Our primary benchmark is SMAC \citep{samvelyan2019}, where decentralized
agents coordinate allied StarCraft II units against the built-in game
AI. Using the default settings, we evaluate nine scenarios: four Hard
tasks (\texttt{2c\_vs\_64zg}, \texttt{3s\_vs\_5z},
\texttt{5m\_vs\_6m}, and \texttt{8m\_vs\_9m}) and five Super Hard tasks
(\texttt{3s5z\_vs\_3s6z}, \texttt{Corridor}, \texttt{6h\_vs\_8z},
\texttt{MMM2}, and \texttt{27m\_vs\_30m}). Performance is measured by
evaluation win rate over training.

The broad baseline comparison uses five seeds and reports the median
win rate with interquartile shading. The controlled Retrace comparison
and adaptive-$\alpha$ study use ten paired seeds and additionally report
AUC, late-training performance, and bootstrap confidence intervals.
We further evaluate SJIWC on two continuous-action Multi-Agent MuJoCo
tasks using ten paired seeds. Detailed protocols and metrics are given
in the corresponding subsections.

\begin{figure*}[!ht]
    \centering
    \begin{subfigure}[b]{0.195\linewidth}
        \includegraphics[width=\linewidth]{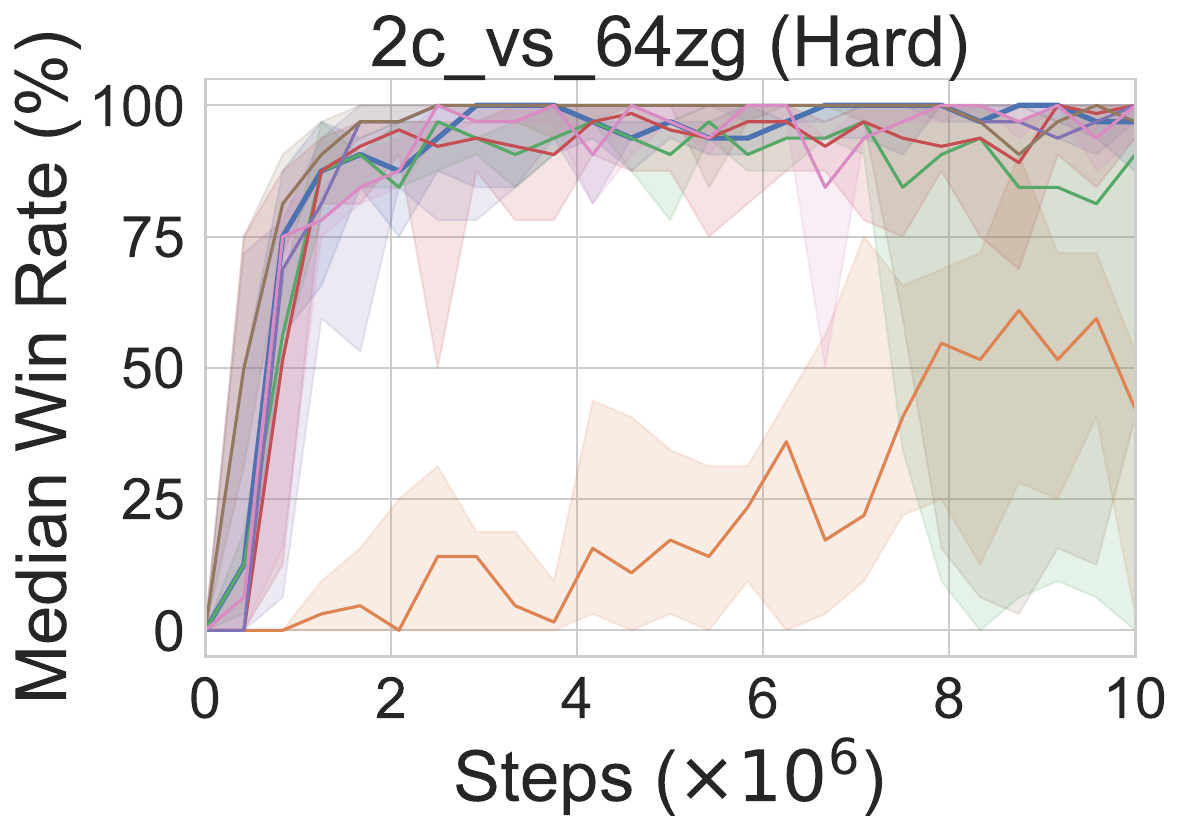}
      \end{subfigure}
      \begin{subfigure}[b]{0.195\linewidth}
        \includegraphics[width=\linewidth]{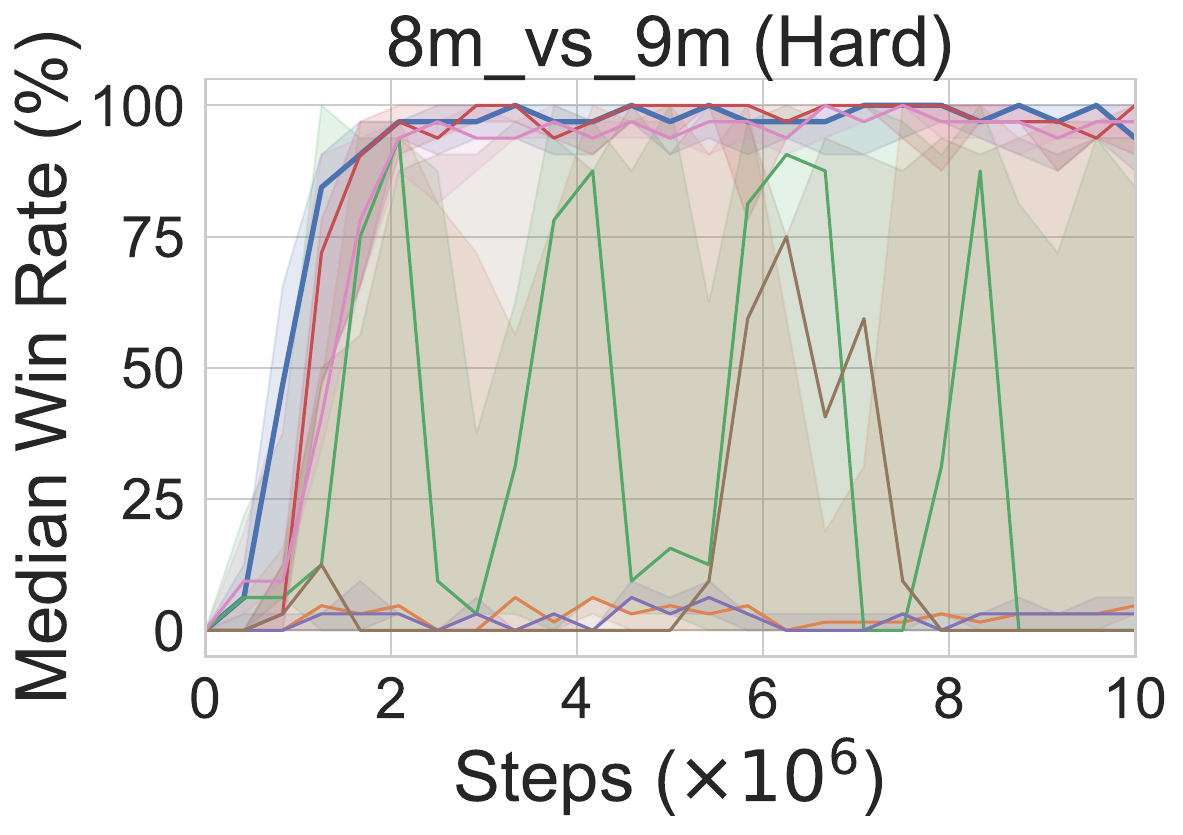}
      \end{subfigure}
      \begin{subfigure}[b]{0.195\linewidth}
        \includegraphics[width=\linewidth]{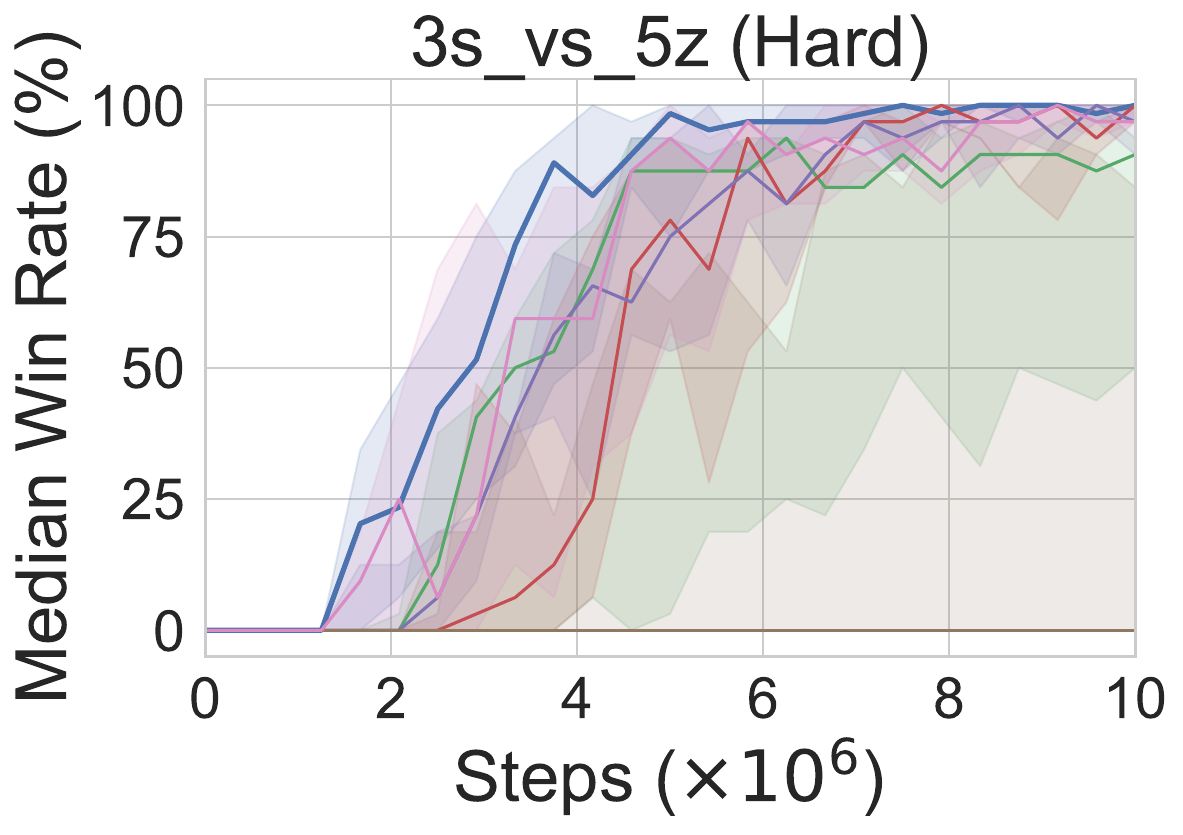}
      \end{subfigure}
    \begin{subfigure}[b]{0.195\linewidth}
        \includegraphics[width=\linewidth]{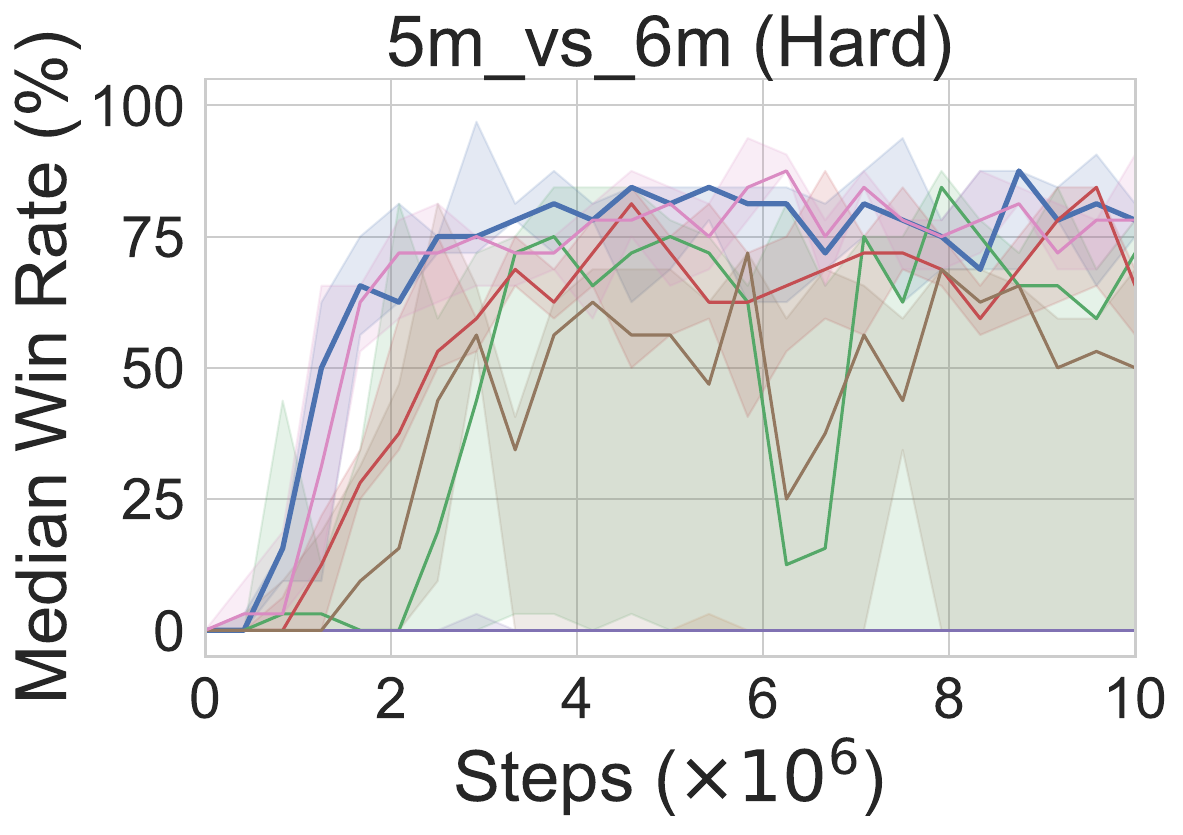}
      \end{subfigure} 
      \begin{subfigure}[b]{0.195\linewidth}
        \includegraphics[width=\linewidth]{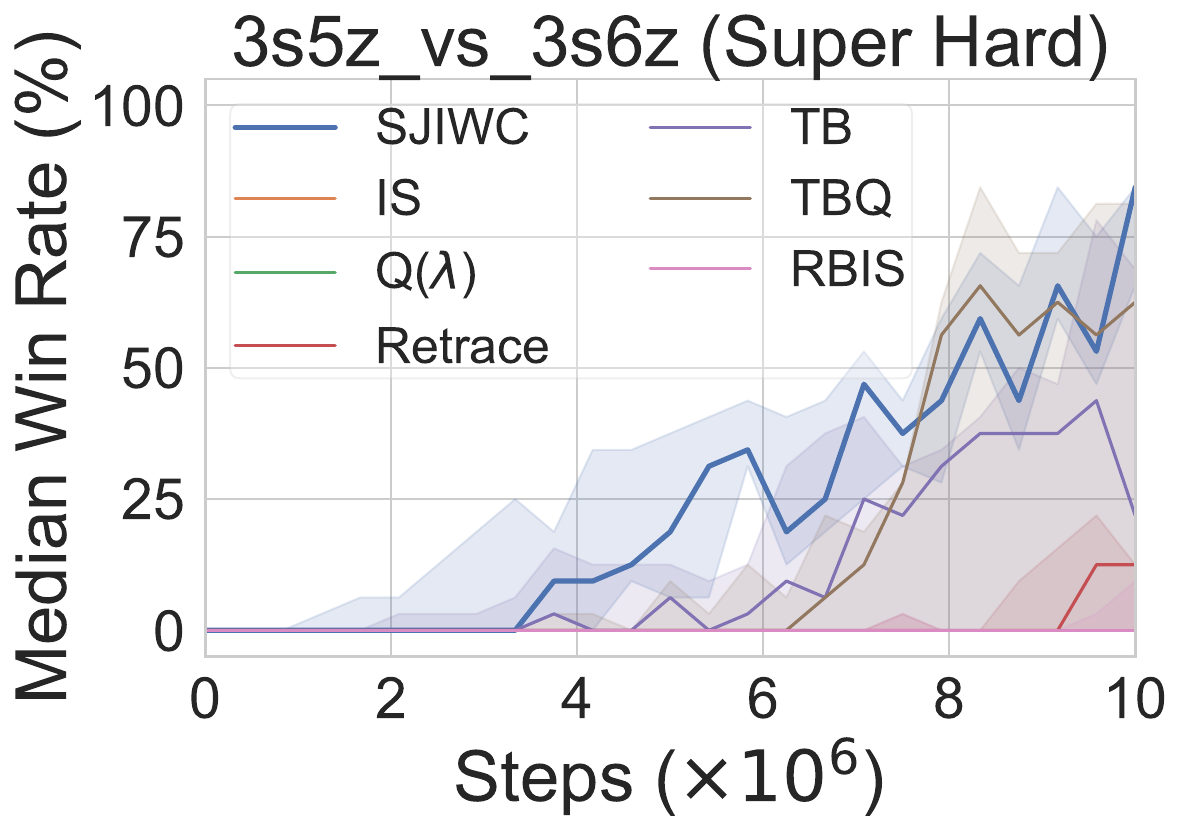}
      \end{subfigure}
      \begin{subfigure}[b]{0.195\linewidth}
        \includegraphics[width=\linewidth]{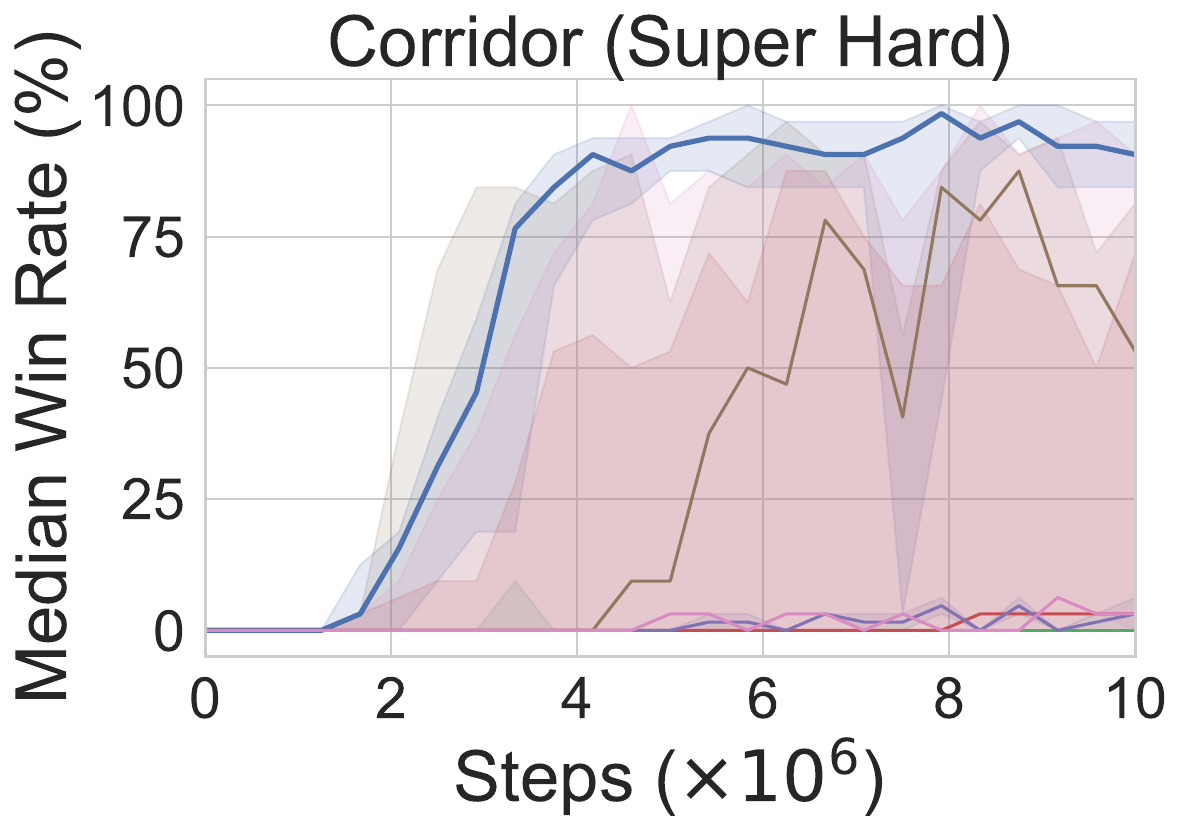}
    \end{subfigure} 
    \begin{subfigure}[b]{0.195\linewidth}
        \includegraphics[width=\linewidth]{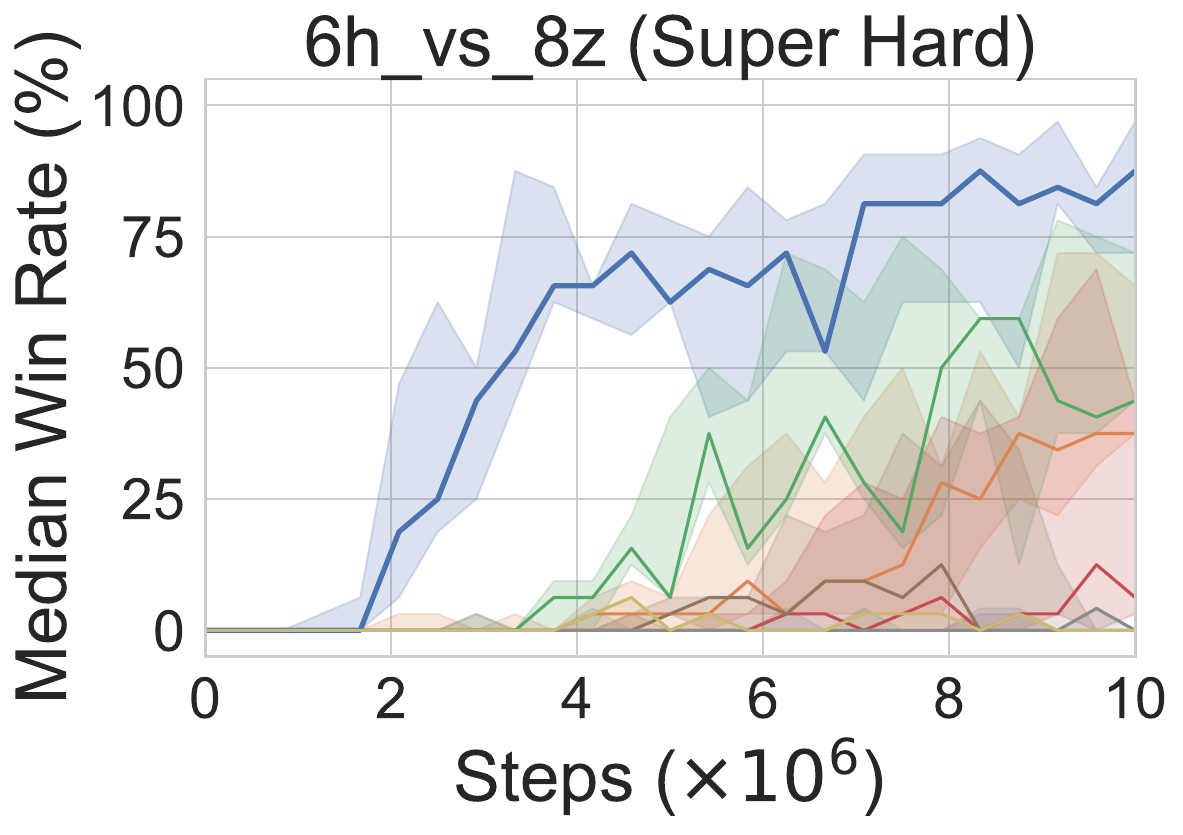}
      \end{subfigure} 
      \begin{subfigure}[b]{0.195\linewidth}
        \includegraphics[width=\linewidth]{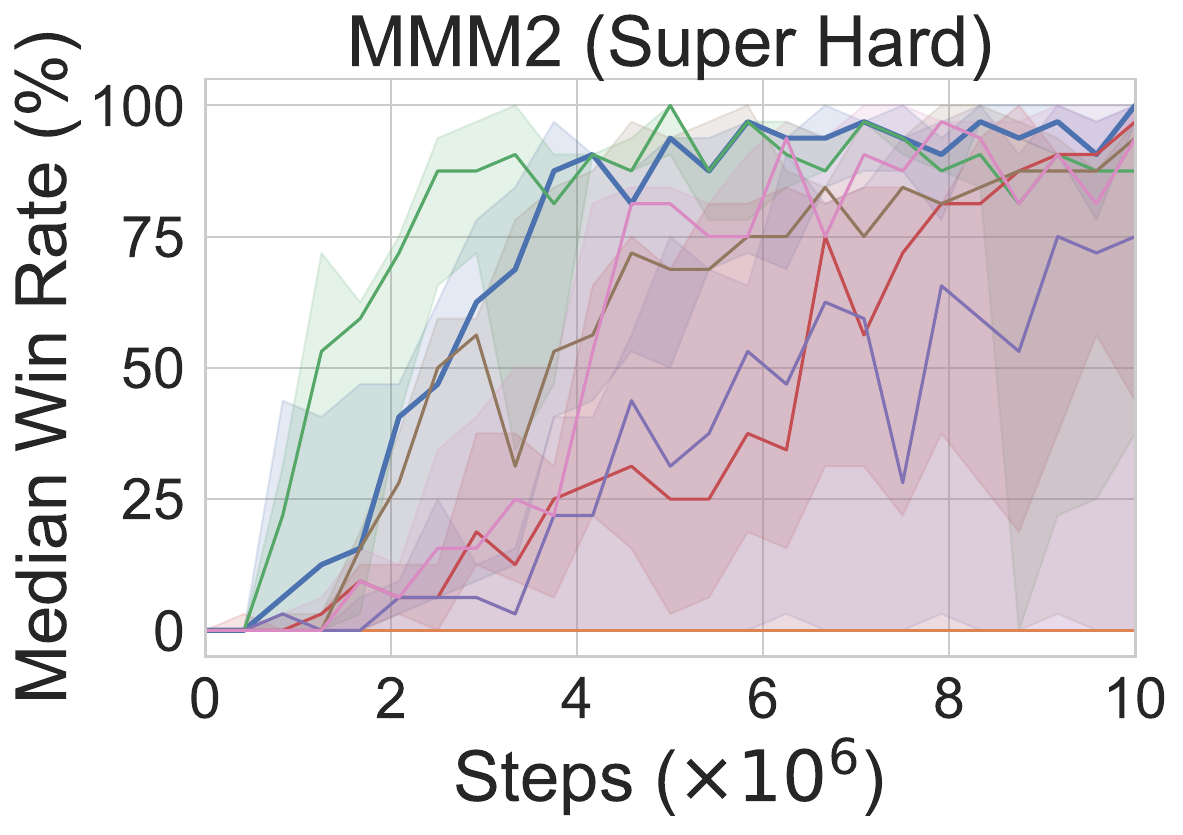}
      \end{subfigure}
      \begin{subfigure}[b]{0.195\linewidth}
        \includegraphics[width=\linewidth]{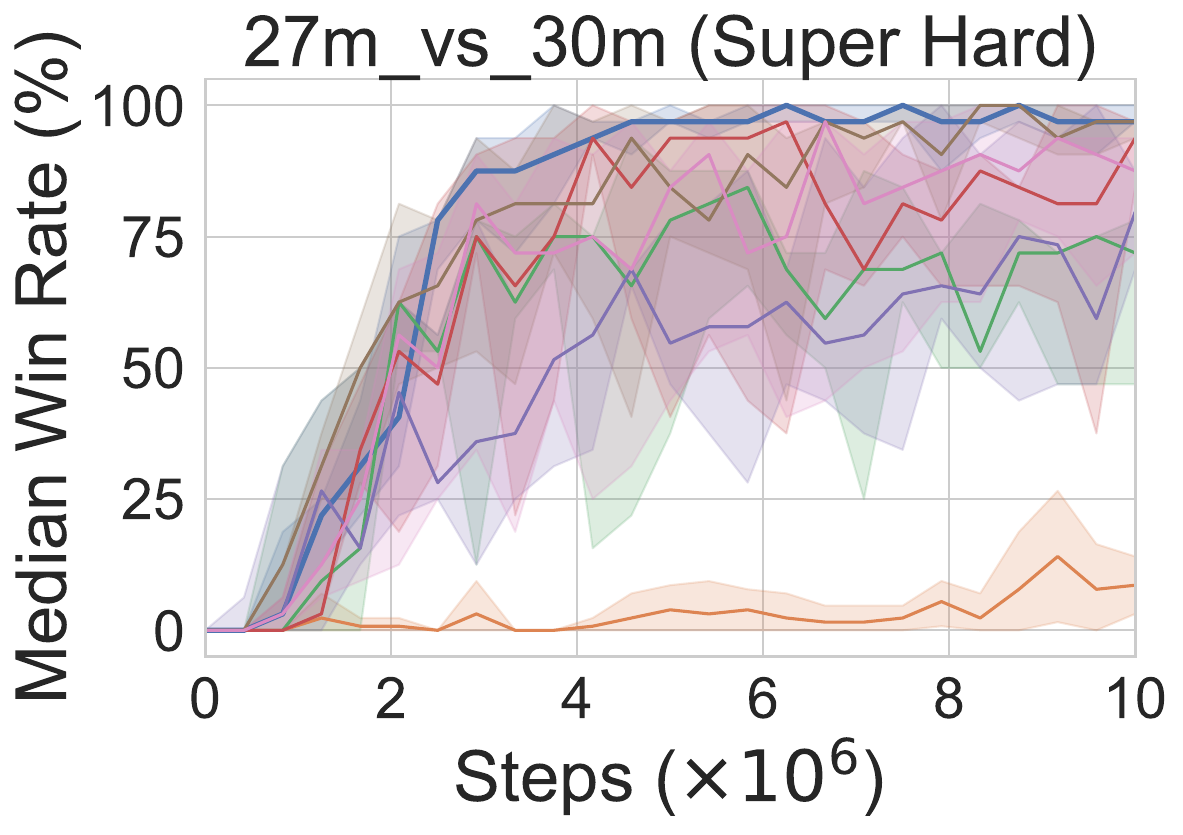}
      \end{subfigure}
   \caption{Performance measured by \textit{median-win-rate} on nine SMAC benchmark environments.}
\label{fig:SJIWCRetrace}
   \end{figure*}

\subsection{Compare with Existing Return-based Off-policy Methods}

This study evaluates SJIWC with $\alpha=2$ by default on SC2 micromanagement tasks in SMAC against representative return-based off-policy baselines, including Importance Sampling (IS) \citep{kahn1951estimation}, Tree-Backup($\lambda$) (TB) \citep{Precup2000E}, Off-policy Q$^{\pi}(\lambda)$ and Q$^{*}(\lambda)$ (Q$(\lambda)$) \citep{Harutyunyan2016Q}, Retrace($\lambda$) (Retrace) \citep{munos2016safe}, Recency-Bounded Importance Sampling (RBIS) \citep{daley2023trajectory}, and Tree-Backup Q($\sigma$) (TBQ) \citep{shi2019tbq}.

We focus on these baselines because they cover representative recursive return-based correction mechanisms. Retrace is the most direct comparison, as both Retrace and SJIWC admit a local recursive Bellman-style operator with per-step trace coefficients, enabling contraction analysis. We do not include Truncated Importance Sampling (TIS) \citep{ionides2008a}, which applies global truncation to cumulative importance weights. This method has different operator structures, whereas our experiments aim to isolate the effect of replacing hard joint clipping in Retrace-style correction with the proposed smooth joint correction.

The experimental results are reported in \cref{fig:SJIWCRetrace}, which compares SJIWC with six return-based off-policy baselines across nine SMAC scenarios, including four Hard and five Super Hard tasks. On the Hard scenarios, SJIWC reaches near-perfect performance on \texttt{2c\_vs\_64zg} and \texttt{8m\_vs\_9m}, and learns faster than most baselines on \texttt{3s\_vs\_5z}. Its performance on \texttt{5m\_vs\_6m} is comparable to the strongest baselines. The clearest gains occur on the Super Hard scenarios \texttt{Corridor} and \texttt{6h\_vs\_8z}: SJIWC reaches a high win rate earlier on \texttt{Corridor} and achieves the highest final median win rate on both maps. It also performs strongly on \texttt{MMM2} and \texttt{27m\_vs\_30m}, although competing methods reach similar final performance, while results on \texttt{3s5z\_vs\_3s6z} remain more variable. 
These results are consistent with the analysis in \cref{sec:SJIWC}, suggesting that smooth joint clipping better preserves useful learning signals while controlling the variance caused by joint importance weights and shows its largest improvements on selected Super Hard tasks.

\subsection{Controlled Statistical Comparison with Retrace}

We compare SJIWC and Retrace on four SMAC tasks using identical
training and evaluation budgets. Each task uses ten paired seeds
($80$ runs in total), with paired runs sharing randomness for
initialization, interaction, replay sampling, exploration, and
evaluation whenever possible.

Let $W_{a,e,s}(t)$ be the evaluation win rate of algorithm $a$ on
task $e$ with seed $s$. We report the budget-normalized area under
the learning curve and the mean over the final 20 evaluation
checkpoints:
\[
\mathrm{AUC}_{a,e,s}
=\frac{1}{T}\int_0^T W_{a,e,s}(t)\,dt,
\quad
\mathrm{Final20}_{a,e,s}
=\frac{1}{20}\sum_{k=K-19}^{K}W_{a,e,s}(t_k).
\]
For either metric $M$, the paired difference is
$\Delta_{e,s}^{M}
=M_{\mathrm{SJIWC},e,s}-M_{\mathrm{Retrace},e,s}$, with task-level
mean $\overline{\Delta}_{e}^{M}
=S^{-1}\sum_{s=1}^{S}\Delta_{e,s}^{M}$. We estimate the probability
of improvement as
\[
\widehat{\mathrm{PoI}}_{e}^{M}
=\frac{1}{S}\sum_{s=1}^{S}
\left(
\mathbf{1}\{\Delta_{e,s}^{M}>0\}
+\frac{1}{2}\mathbf{1}\{\Delta_{e,s}^{M}=0\}
\right).
\]
We report 95\% CIs from 10,000 paired bootstrap resamples. Aggregate
results weight tasks equally and use task-stratified resampling.

\begin{table*}[t]
    \centering
    \caption{SJIWC versus Retrace over ten paired seeds. Results are
mean$\pm$SD; $\Delta$ denotes the paired difference in percentage
points with 95\% CI, and PoI denotes probability of improvement.
Final20 averages the final 20 checkpoints; bold indicates CIs
excluding zero.}
    \label{tab:paired_retrace}
    \footnotesize
    \setlength{\tabcolsep}{3pt}
    \renewcommand{\arraystretch}{1.05}
    \resizebox{\textwidth}{!}{%
    \begin{tabular}{@{}lccccccc@{}}
        \toprule
        & \multicolumn{3}{c}{AUC}
        & \multicolumn{3}{c}{Final20}
        & PoI-AUC \\
        \cmidrule(lr){2-4}
        \cmidrule(lr){5-7}
        Environment
        & SJIWC & Retrace & $\Delta$ [95\% CI]
        & SJIWC & Retrace & $\Delta$ [95\% CI]
        & [95\% CI] \\
        \midrule
        \texttt{8m\_vs\_9m}
        & $87.52{\pm}2.31$
        & $86.49{\pm}2.26$
        & $+1.03\;[-0.35,\,2.58]$
        & $95.15{\pm}1.24$
        & $95.39{\pm}1.54$
        & $-0.24\;[-1.33,\,0.85]$
        & $0.60\;[0.30,\,0.90]$ \\

        \texttt{5m\_vs\_6m}
        & $68.22{\pm}3.94$
        & $60.99{\pm}5.19$
        & $\mathbf{+7.23\;[4.68,\,10.11]}$
        & $76.95{\pm}5.02$
        & $73.58{\pm}6.25$
        & $\mathbf{+3.37\;[0.18,\,6.99]}$
        & $1.00\;[1.00,\,1.00]$ \\

        \texttt{2c\_vs\_64zg}
        & $91.15{\pm}2.33$
        & $87.09{\pm}2.92$
        & $\mathbf{+4.07\;[2.75,\,5.42]}$
        & $97.46{\pm}2.11$
        & $96.41{\pm}2.18$
        & $+1.05\;[-0.29,\,2.67]$
        & $1.00\;[1.00,\,1.00]$ \\

        \texttt{MMM2}
        & $45.45{\pm}29.46$
        & $16.36{\pm}17.74$
        & $\mathbf{+29.09\;[11.20,\,45.00]}$
        & $65.64{\pm}36.44$
        & $35.01{\pm}36.76$
        & $\mathbf{+30.62\;[0.74,\,58.59]}$
        & $0.90\;[0.70,\,1.00]$ \\

        \midrule
        \textbf{Aggregate}
        & $\mathbf{73.09{\pm}23.35}$
        & $\mathbf{62.73{\pm}30.51}$
        & $\mathbf{+10.35\;[5.79,\,14.49]}$
        & $\mathbf{83.80{\pm}22.16}$
        & $\mathbf{75.10{\pm}30.94}$
        & $\mathbf{+8.70\;[1.12,\,15.86]}$
        & $\mathbf{0.88\;[0.78,\,0.95]}$ \\
        \bottomrule
    \end{tabular}%
    }
\end{table*}

Table~\ref{tab:paired_retrace} shows positive AUC differences on all four tasks, with confidence intervals excluding zero on \texttt{5m\_vs\_6m}, \texttt{2c\_vs\_64zg}, and \texttt{MMM2}. Final20 also improves on \texttt{5m\_vs\_6m} and \texttt{MMM2}, with both intervals excluding zero. On \texttt{2c\_vs\_64zg}, the AUC improvement is clearer than the Final20 difference, suggesting that the main benefit occurs during learning. On \texttt{8m\_vs\_9m}, both difference intervals include zero, providing no clear evidence of an advantage for either method. Across tasks, SJIWC achieves an aggregate AUC gain of $10.35$ [95\% CI: $5.79,\,14.49$] and a Final20 gain of $8.70$ [$1.12,\,15.86$] percentage points. The aggregate PoI-AUC is $0.88$ [$0.78,\,0.95$], indicating higher AUC in most evaluated task--seed pairs. The largest gains occur on \texttt{MMM2}, although its wide intervals reflect substantial variability across runs. These results support improved performance throughout training and higher late-training performance over Retrace under matched experimental conditions.

\subsection{Evaluation on \texorpdfstring{$\alpha$}{alpha}}

\textbf{Impact of $\alpha$:}
The parameter $\alpha$ controls the strength of off-policy attenuation.
Increasing $\alpha$ raises the transformed coefficient for every
positive joint ratio, thereby retaining more multi-step learning
signal but also increasing the influence of off-policy samples.
Moreover, as $\alpha$ increases, the transformation saturates more
quickly toward one, reducing its ability to distinguish among moderate
and large ratios. Smaller $\alpha$ gives lower coefficients and
stronger variance control, but may attenuate long-horizon learning
signals. The best performance is therefore expected at an intermediate
value of $\alpha$.

\begin{figure*}[!ht]
\centering
        \begin{subfigure}[b]{0.24\linewidth}
            \includegraphics[width=\linewidth]{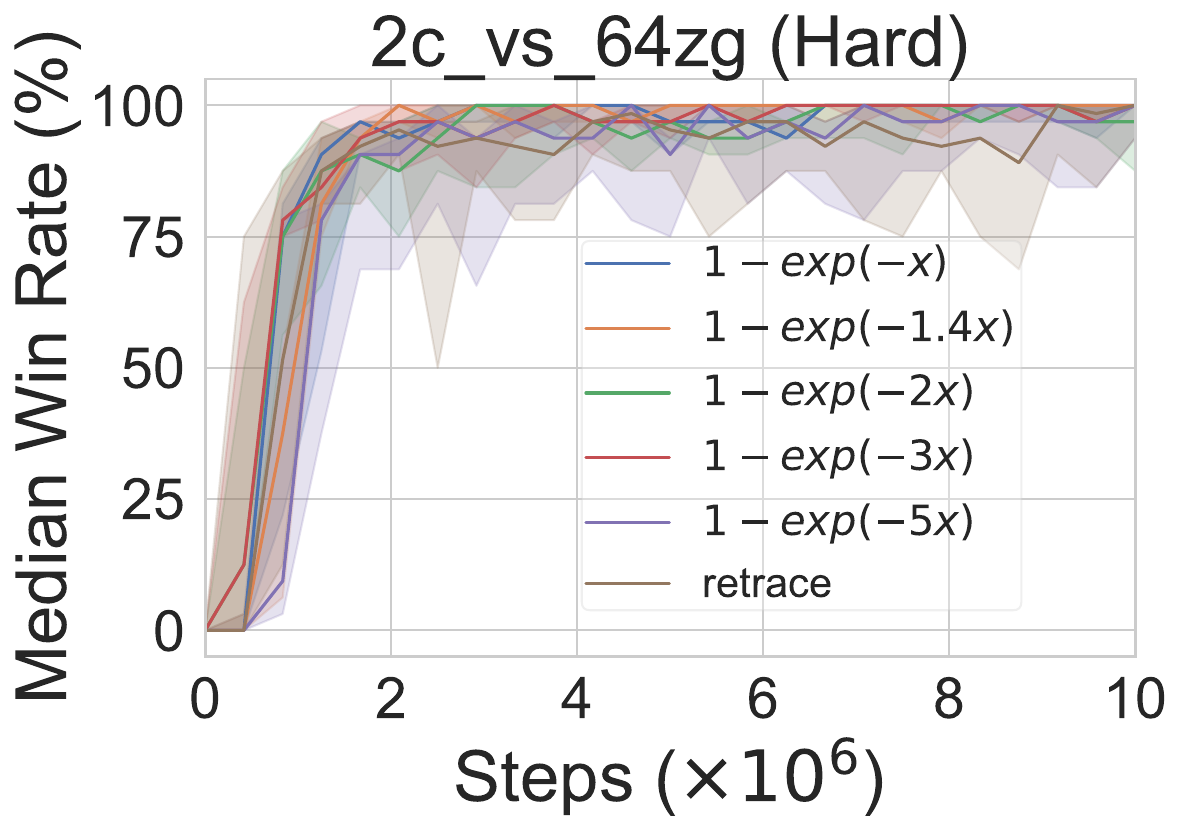}
          \end{subfigure}
          \begin{subfigure}[b]{0.24\linewidth}
            \includegraphics[width=\linewidth]{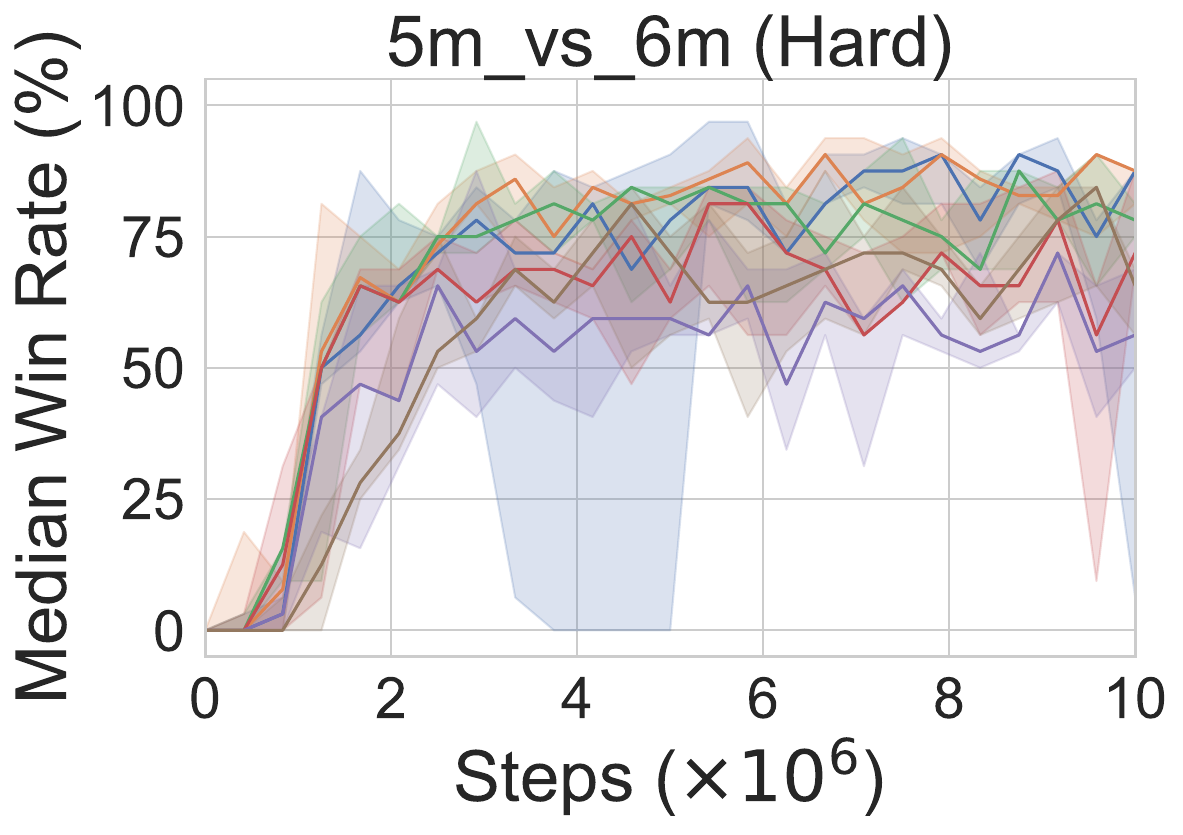}
          \end{subfigure}
          \begin{subfigure}[b]{0.24\linewidth}
            \includegraphics[width=\linewidth] {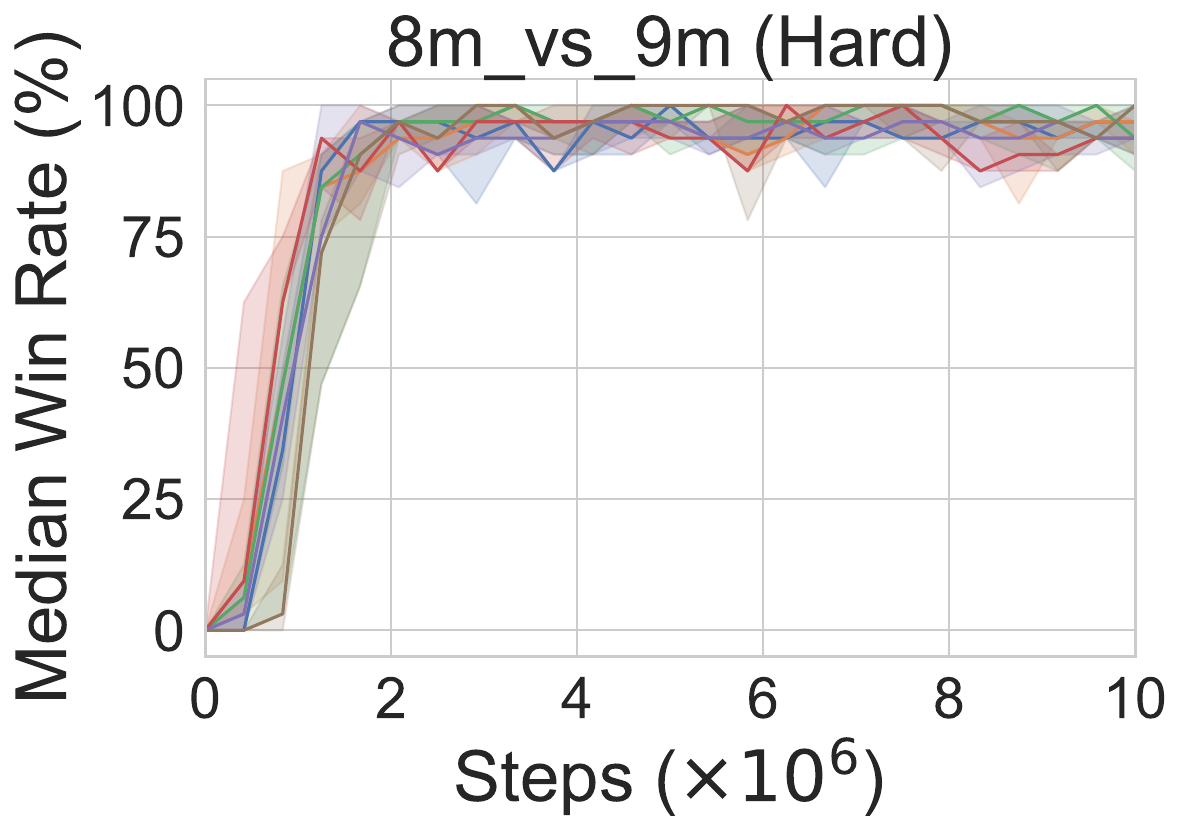}       
        \end{subfigure}
          \begin{subfigure}[b]{0.24\linewidth}
            \includegraphics[width=\linewidth]{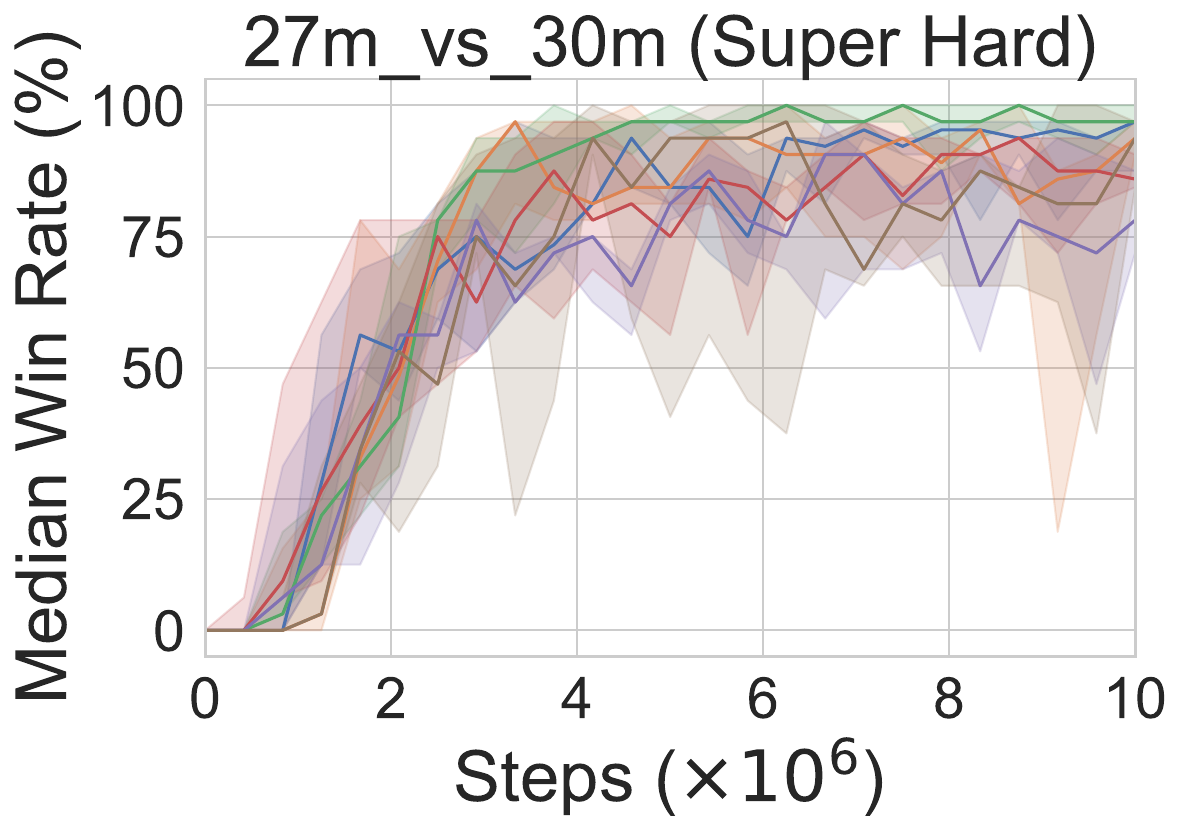}      
          \end{subfigure}
   \caption{Effect of $\alpha$ on SJIWC performance.}
      \label{fig:alpha}
\end{figure*}  

The results in \cref{fig:alpha} support this trade-off. Performance is
generally strongest for $\alpha$ between 1 and 2. At $\alpha=4$ or
$5$, the coefficients approach one rapidly, weakening off-policy
attenuation and reducing discrimination among joint ratios. In
contrast, $\alpha=1$ provides more conservative trace coefficients but
may suppress useful long-horizon signals. Values around
$\alpha=1.4$--$2$ provide the best empirical balance.

\begin{table}[t]
    \centering
    \caption{Adaptive versus fixed $\alpha$ over ten seeds
    (mean$\pm$SD). F20 denotes Final 20; bold indicates the highest mean.}
    \label{tab:adaptive_alpha}
    \footnotesize
    \setlength{\tabcolsep}{2.5pt}
    \renewcommand{\arraystretch}{1.05}
    \resizebox{\columnwidth}{!}{%
    \begin{tabular}{@{}lcccc@{}}
        \toprule
        & \multicolumn{2}{c}{\texttt{5m\_vs\_6m}}
        & \multicolumn{2}{c}{\texttt{8m\_vs\_9m}} \\
        \cmidrule(lr){2-3}
        \cmidrule(lr){4-5}
        Setting & AUC & F20 & AUC & F20 \\
        \midrule
        $\alpha=1$
        & $68.67{\pm}8.15$
        & $73.73{\pm}26.05$
        & $87.21{\pm}2.49$
        & $\mathbf{95.98{\pm}1.22}$ \\

        $\alpha=1.4$
        & $68.22{\pm}3.94$
        & $76.95{\pm}5.02$
        & $75.83{\pm}20.21$
        & $88.19{\pm}15.06$ \\

        $\alpha=2$
        & $66.02{\pm}3.04$
        & $74.81{\pm}3.12$
        & $\mathbf{87.52{\pm}2.31}$
        & $95.15{\pm}1.24$ \\

        Adaptive
        & $\mathbf{69.42{\pm}4.50}$
        & $\mathbf{79.02{\pm}5.35}$
        & $87.32{\pm}2.49$
        & $95.40{\pm}1.19$ \\
        \bottomrule
    \end{tabular}%
    }
\end{table}

\textbf{Adaptive selection of $\alpha$:} We compare Soft Safe-Max with fixed $\alpha\in\{1,1.4,2\}$ on \texttt{5m\_vs\_6m} and \texttt{8m\_vs\_9m}, using identical experimental configurations and ten paired seeds. We report AUC and Final20 using the definitions above, with paired 95\% bootstrap confidence intervals for differences between adaptive and fixed settings.

On \texttt{5m\_vs\_6m}, adaptive selection achieves the highest mean AUC and Final20 in Table~\ref{tab:adaptive_alpha}. Relative to fixed $\alpha=2$, its gains are $3.40$ [95\% CI: $0.94,\,5.59$] and $4.21$ [$1.31,\,6.71$] percentage points, respectively, with improvements in nine of ten seed pairs for both metrics. Differences from $\alpha=1$ and $\alpha=1.4$ are less conclusive, as their intervals include zero.
On \texttt{8m\_vs\_9m}, adaptive selection achieves performance close to the strongest fixed settings. It improves over $\alpha=1.4$ by $11.49$ [$0.55,\,24.17$] AUC points and $7.21$ [$0.39,\,17.17$] Final20 points, while differences from $\alpha=1$ and $\alpha=2$ have intervals containing zero. These results support adaptive selection as a practical alternative to choosing a separate fixed $\alpha$ for each task.

\subsection{Evaluation on Continuous-Action Tasks}

We adapted FACMAC \cite{peng2021facmac} to evaluate SJIWC beyond SMAC on two continuous-action tasks from Multi-Agent MuJoCo: 2-Agent Humanoid and 2-Agent Humanoid Standup. These tasks require agents to coordinate joint torques to move forward while maintaining balance, or to rise from the ground, respectively. We integrate SJIWC into an actor--critic framework to construct multi-step critic targets. The Retrace baseline uses the same framework, with identical actor and critic architectures, training budgets, and other experimental settings; only the critic-target correction mechanism differs.

We use ten paired seeds and report the AUC of the evaluation-return curve and the average return over the final 20\% of evaluation checkpoints, denoted Final20\%. Table~\ref{tab:mujoco_results} reports means and standard deviations across seeds, together with paired differences and 95\% bootstrap confidence intervals.

\begin{table}[t]
    \centering
    \caption{SJIWC versus Retrace on two-agent MuJoCo over ten paired
    seeds (mean$\pm$SD). $\Delta$ is SJIWC minus Retrace with 95\% CI;
    F20 averages the final 20\% of evaluations. Bold $\Delta$ values
    have CIs excluding zero.}
    \label{tab:mujoco_results}
    \footnotesize
    \setlength{\tabcolsep}{2.5pt}
    \renewcommand{\arraystretch}{1.05}
    \resizebox{\columnwidth}{!}{%
    \begin{tabular}{@{}lccc@{}}
        \toprule
        Metric & SJIWC & Retrace & $\Delta$ [95\% CI] \\
        \midrule
        \multicolumn{4}{@{}l}{\textit{Humanoid}} \\
        AUC
        & $\mathbf{550.65{\pm}16.01}$
        & $509.55{\pm}18.95$
        & $\mathbf{+41.11\;[24.81,\,57.88]}$ \\
        F20
        & $\mathbf{583.26{\pm}31.93}$
        & $554.04{\pm}26.95$
        & $+29.21\;[-0.65,\,67.21]$ \\

        \midrule
        \multicolumn{4}{@{}l}{\textit{Humanoid Standup} ($\times10^3$)} \\
        AUC
        & $\mathbf{141.36{\pm}2.87}$
        & $123.59{\pm}6.78$
        & $\mathbf{+17.77\;[12.49,\,23.04]}$ \\
        F20
        & $\mathbf{152.06{\pm}2.49}$
        & $142.98{\pm}5.80$
        & $\mathbf{+9.08\;[5.21,\,14.06]}$ \\
        \bottomrule
    \end{tabular}%
    }
\end{table}

SJIWC achieves higher AUC on both tasks, with both difference intervals excluding zero. On 2-Agent Humanoid, the Final20\% difference is positive but its interval includes zero, providing less conclusive evidence of a final-performance gain. On 2-Agent Humanoid Standup, both AUC and Final20\% improve, indicating benefits throughout training and during its final stage. All ten seed pairs favor SJIWC in AUC on each task, giving an empirical paired probability of improvement of $1.00$. These results extend the evidence for SJIWC to continuous-action
settings, showing clear AUC gains on both tasks and the strongest
overall evidence on Humanoid Standup.

\section{Conclusion}

We proposed SJIWC to regulate joint importance correction
in off-policy MARL, where small joint ratios can strongly
attenuate multi-step learning signals. Its bounded, monotone
transformation provides tunable coefficient strength, while
Soft Safe-Max adapts this strength relative to Joint Retrace.
We established the target-policy fixed point, derived a
sufficient condition for contraction, and bounded evaluation
and soft policy-improvement error propagation. Controlled
analysis illustrates the trade-off between trace retention
and target variability. Experiments on SMAC and Multi-Agent
MuJoCo, together with integration into existing MARL methods,
demonstrate improved learning efficiency on the evaluated
tasks. These findings support adaptive control of joint
correction weights as a practical approach to using
multi-step off-policy experience.

\newpage



\bibliographystyle{ACM-Reference-Format} 
\bibliography{AAMAS_2027}


\newpage
\appendix
\onecolumn

\section{Proof of \texorpdfstring{\cref{thm:contraction}}{Theorem 6.1}}
\label{app:proof_contraction}

\begin{proof}
For compactness, let
$x=(s,\boldsymbol{\tau})$. Define
\[
(P^{\boldsymbol{\pi}}Q)(x,\boldsymbol{a})
=
\mathbb{E}_{x'\mid x,\boldsymbol{a}}
\sum_{\boldsymbol{a}'}
\boldsymbol{\pi}(\boldsymbol{a}'\mid\boldsymbol{\tau}')
Q(x',\boldsymbol{a}')
\]
and
\[
(P^{c\boldsymbol{\beta}}Q)(x,\boldsymbol{a})
=
\mathbb{E}_{x'\mid x,\boldsymbol{a}}
\sum_{\boldsymbol{a}'}
\boldsymbol{\beta}(\boldsymbol{a}'\mid\boldsymbol{\tau}')
c(\boldsymbol{\tau}',\boldsymbol{a}')
Q(x',\boldsymbol{a}').
\]
The forward-view operator can be written as
\[
\mathcal{R}^{\boldsymbol{\pi}}Q
=
Q+
(I-\gamma P^{c\boldsymbol{\beta}})^{-1}
(\mathcal{T}^{\boldsymbol{\pi}}Q-Q).
\]
Because
$\|P^{c\boldsymbol{\beta}}\|_\infty\leq c_{\max}$,
\[
\left\|
(I-\gamma P^{c\boldsymbol{\beta}})^{-1}
\right\|_\infty
\leq
\frac{1}{1-\gamma c_{\max}}.
\]

For two bounded functions $Q$ and $Q'$, algebraic rearrangement gives
\[
\mathcal{R}^{\boldsymbol{\pi}}Q
-
\mathcal{R}^{\boldsymbol{\pi}}Q'
=
\gamma
(I-\gamma P^{c\boldsymbol{\beta}})^{-1}
(P^{\boldsymbol{\pi}}-P^{c\boldsymbol{\beta}})
(Q-Q').
\]
Moreover,
\[
\|P^{\boldsymbol{\pi}}-P^{c\boldsymbol{\beta}}\|_\infty
\leq d_{\max}.
\]
Therefore,
\[
\|\mathcal{R}^{\boldsymbol{\pi}}Q
-
\mathcal{R}^{\boldsymbol{\pi}}Q'\|_\infty
\leq
\frac{\gamma d_{\max}}
     {1-\gamma c_{\max}}
\|Q-Q'\|_\infty
=
\kappa\|Q-Q'\|_\infty.
\]
When $\kappa<1$, the operator is a contraction.

Finally, because
$\mathcal{T}^{\boldsymbol{\pi}}Q^{\boldsymbol{\pi}}
=Q^{\boldsymbol{\pi}}$,
\[
\mathcal{R}^{\boldsymbol{\pi}}
Q^{\boldsymbol{\pi}}
=
Q^{\boldsymbol{\pi}}.
\]
Hence, by contraction,
$Q^{\boldsymbol{\pi}}$ is the unique fixed point.
\end{proof}

\section{Proof of \texorpdfstring{\cref{theorem:two}}{Theorem 6.2}}\label{app:proof3}
\begin{proof}

Let $T$ be the optimal Bellman operator:
\[
(TQ)(\tau,u)=r(\tau,u)+\gamma\mathbb{E}_{\tau'}\left[\max_{u'}Q(\tau',u')\right],
\]
and let $T^{\pi_k}$ be the Bellman operator under policy $\pi_k$:
\[
(T^{\pi_k}Q)(\tau,u)
=
r(\tau,u)+\gamma\mathbb{E}_{\tau'}\mathbb{E}_{u'\sim \pi_k}
\left[Q(\tau',u')\right].
\]
Since $T$ is a $\gamma$-contraction and $Q^*_{tot}$ is its unique fixed point,
\[
TQ^*_{tot}=Q^*_{tot}.
\]
By construction,
\[
Q_{k+1}=\mathcal{R}^{\pi_k}Q_k.
\]
Using the triangle inequality,
\[
\begin{aligned}
\|Q_{k+1}-Q^*_{tot}\|_\infty
&=
\|\mathcal{R}^{\pi_k}Q_k-TQ^*_{tot}\|_\infty \\
&\le
\|\mathcal{R}^{\pi_k}Q_k-TQ_k\|_\infty
+
\|TQ_k-TQ^*_{tot}\|_\infty .
\end{aligned}
\]
For the first term,
\[
\begin{aligned}
\|\mathcal{R}^{\pi_k}Q_k-TQ_k\|_\infty
&\le
\|\mathcal{R}^{\pi_k}Q_k-T^{\pi_k}Q_k\|_\infty
+
\|T^{\pi_k}Q_k-TQ_k\|_\infty \\
&\le
\epsilon^{\mathrm{eval}}_k+\epsilon^{\mathrm{soft}}_k
=
\epsilon_k .
\end{aligned}
\]
For the second term, by contraction of $T$,
\[
\|TQ_k-TQ^*_{tot}\|_\infty
\le
\gamma\|Q_k-Q^*_{tot}\|_\infty .
\]
Therefore,
\[
\|Q_{k+1}-Q^*_{tot}\|_\infty
\le
\gamma\|Q_k-Q^*_{tot}\|_\infty+\epsilon_k .
\]
Unrolling the recursion gives
\[
\|Q_{k+1}-Q^*_{tot}\|_\infty
\le
\gamma^{k+1}\|Q_0-Q^*_{tot}\|_\infty
+
\sum_{j=0}^{k}\gamma^{k-j}\epsilon_j .
\]
If $\epsilon_k\le\bar{\epsilon}$ for all $k$, then
\[
\limsup_{k\to\infty}\|Q_k-Q^*_{tot}\|_\infty
\le
\frac{\bar{\epsilon}}{1-\gamma}.
\]
If $\epsilon_k\to 0$, the discounted error sum vanishes, and hence
\[
Q_k\to Q^*_{tot}.
\]
This completes the proof.

\end{proof}

\section{Pseudocode of SJIWC}\label{app:D}

\begin{algorithm}
\caption{SJIWC}
\label{alg:1}
\begin{algorithmic}[1]
\STATE Initialize the mixing-network parameters $\psi$, individual
critic parameters $\boldsymbol{\phi}=\{\phi^i\}_{i=1}^{N}$, replay
buffer $\mathcal{D}$, and temperature $\rho\leftarrow\rho_0$.

\FOR{episode $=1,2,\ldots$}
    \STATE Initialize the environment and observe
    $\boldsymbol{\tau}_0=\{\tau_0^i\}_{i=1}^{N}$.

    \FOR{$t=0,1,\ldots$ until termination}
        \FOR{each agent $i\in\{1,\ldots,N\}$}
            \STATE Compute the current Boltzmann policy
            \[
            \pi^i(a^i\mid\tau_t^i)
            =
            \frac{
            \exp\!\left(Q^i(\tau_t^i,a^i;\phi^i)/\rho\right)}
            {\sum_{\hat a^i\in\mathcal{A}^i}
            \exp\!\left(Q^i(\tau_t^i,\hat a^i;\phi^i)/\rho\right)}.
            \]
            \STATE Set $\beta_t^i=\pi^i$ and sample
            $a_t^i\sim\beta_t^i(\cdot\mid\tau_t^i)$.
        \ENDFOR

        \STATE Execute
        $\boldsymbol{a}_t=(a_t^1,\ldots,a_t^N)$ and observe
        $r_t$, $\boldsymbol{\tau}_{t+1}$, and $d_t$.
        \STATE\label{alg:store} Store
        \[
        \left(
        \boldsymbol{\tau}_t,\boldsymbol{a}_t,r_t,
        \boldsymbol{\tau}_{t+1},d_t,
        \{\beta_t^i(a_t^i\mid\tau_t^i)\}_{i=1}^{N}
        \right)
        \]
        in $\mathcal{D}$.
        \STATE Update
        $\rho\leftarrow\max(\rho_{\min},\rho\sigma)$.
    \ENDFOR

    \STATE Sample a mini-batch $B$ of trajectory segments from
    $\mathcal{D}$.
    \STATE For each replayed action, compute the current target-policy
probability and $\xi_t^{\mathrm{joint}}$.
\STATE Sample
$\widetilde{a}_{t+1}^i
\sim\pi^i(\cdot\mid\tau_{t+1}^i)$ for each agent and form
$\widetilde{\boldsymbol{a}}_{t+1}$.
\STATE Set $c_t=\lambda\xi_t^{\mathrm{joint}}$ and compute
$y_{tot,t}$ backward using \cref{eq:sjiwc_target}.

    \STATE Update $\psi$ and $\boldsymbol{\phi}$ by minimizing
    \[
    \mathcal{L}(\psi,\boldsymbol{\phi})
    =
    \mathbb{E}_{B}
    \left[
    \left(
    y_{tot,t}
    -
    Q_{tot}(\boldsymbol{\tau}_t,\boldsymbol{a}_t;
            \psi,\boldsymbol{\phi})
    \right)^2
    \right].
    \]
\ENDFOR
\end{algorithmic}
\end{algorithm}

\paragraph{Behavior-policy recording (line \ref{alg:store}).}
The policy used to collect a transition is recorded as its behavior
policy. During replay, its stored action probabilities are combined
with those of the current target policy to compute the joint
importance ratio.

\section{Additional Experimental Results}
\label{app:additional_experiments}

\subsection*{Integrating SJIWC into Existing MARL Methods}

\begin{figure*}[!ht]
\centering
        \begin{subfigure}[b]{0.24\linewidth}
            \includegraphics[width=\linewidth]{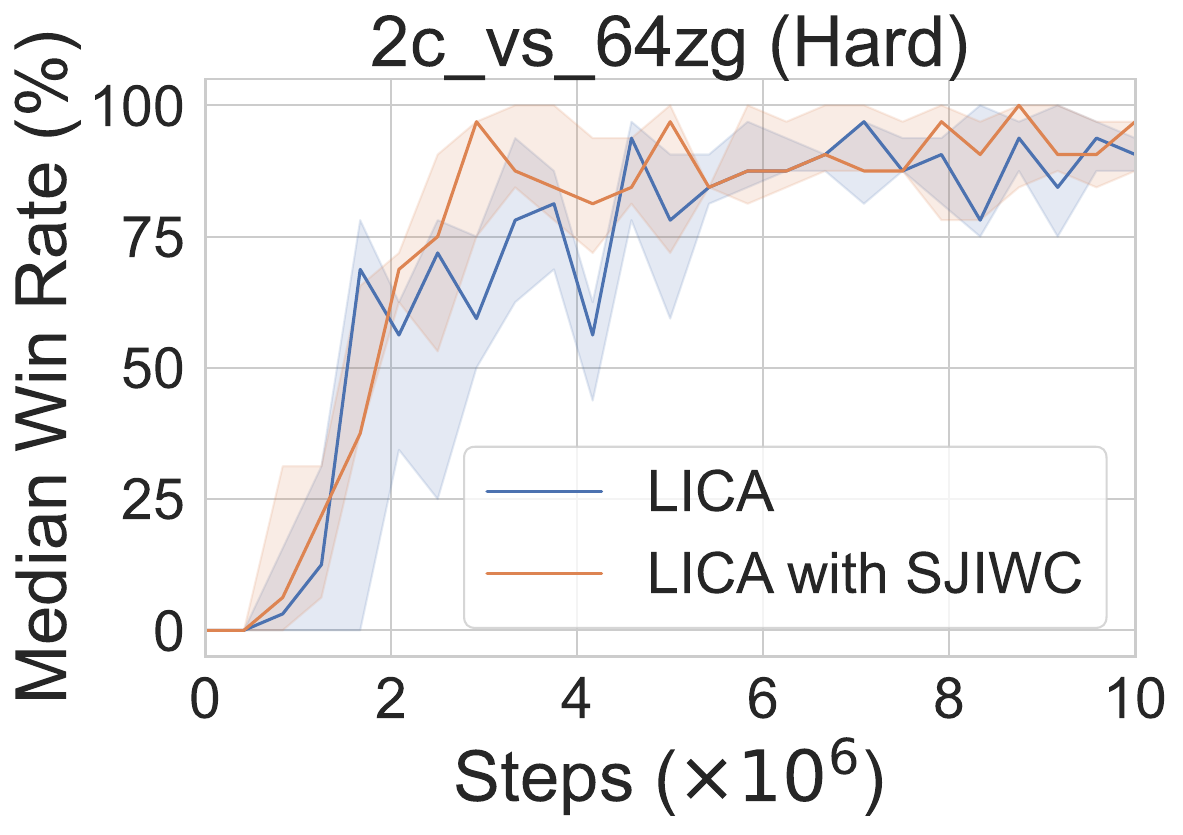}
          \end{subfigure}
          \begin{subfigure}[b]{0.24\linewidth}
            \includegraphics[width=\linewidth]{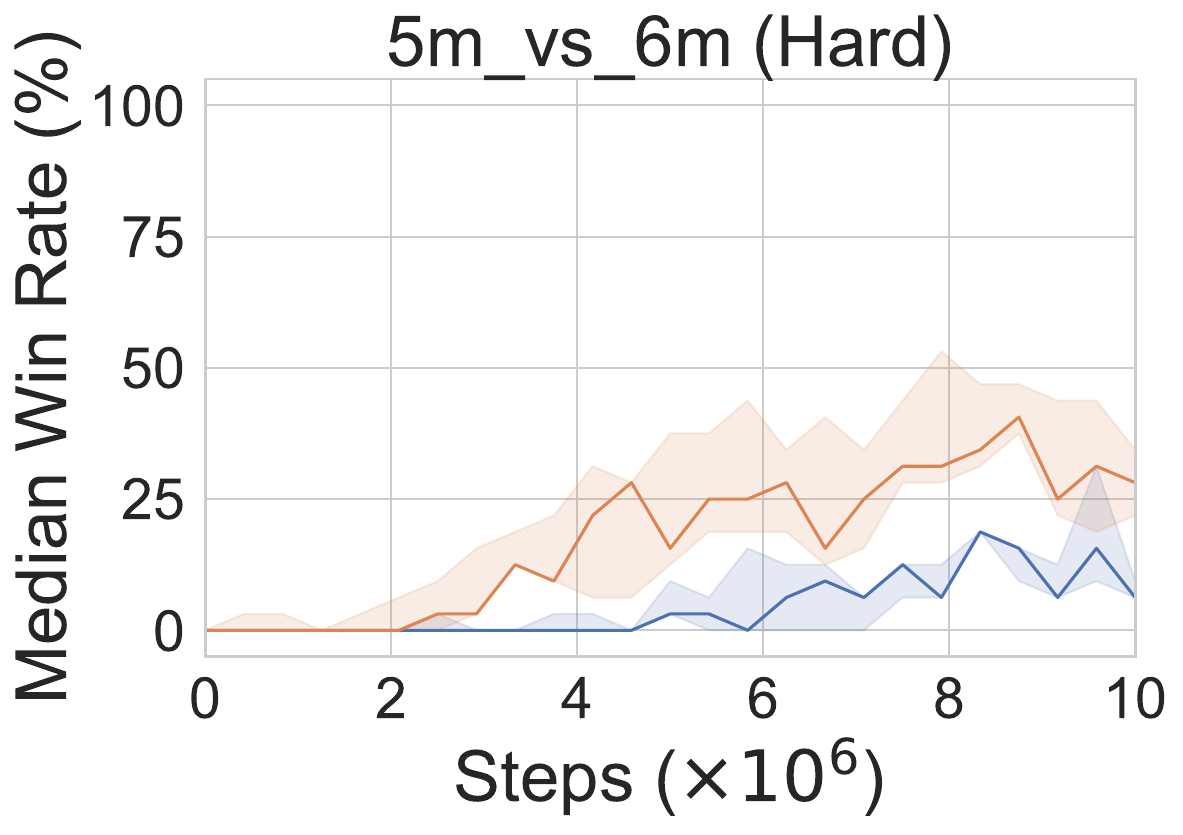}
          \end{subfigure}
            \begin{subfigure}[b]{0.24\linewidth}
            \includegraphics[width=\linewidth]{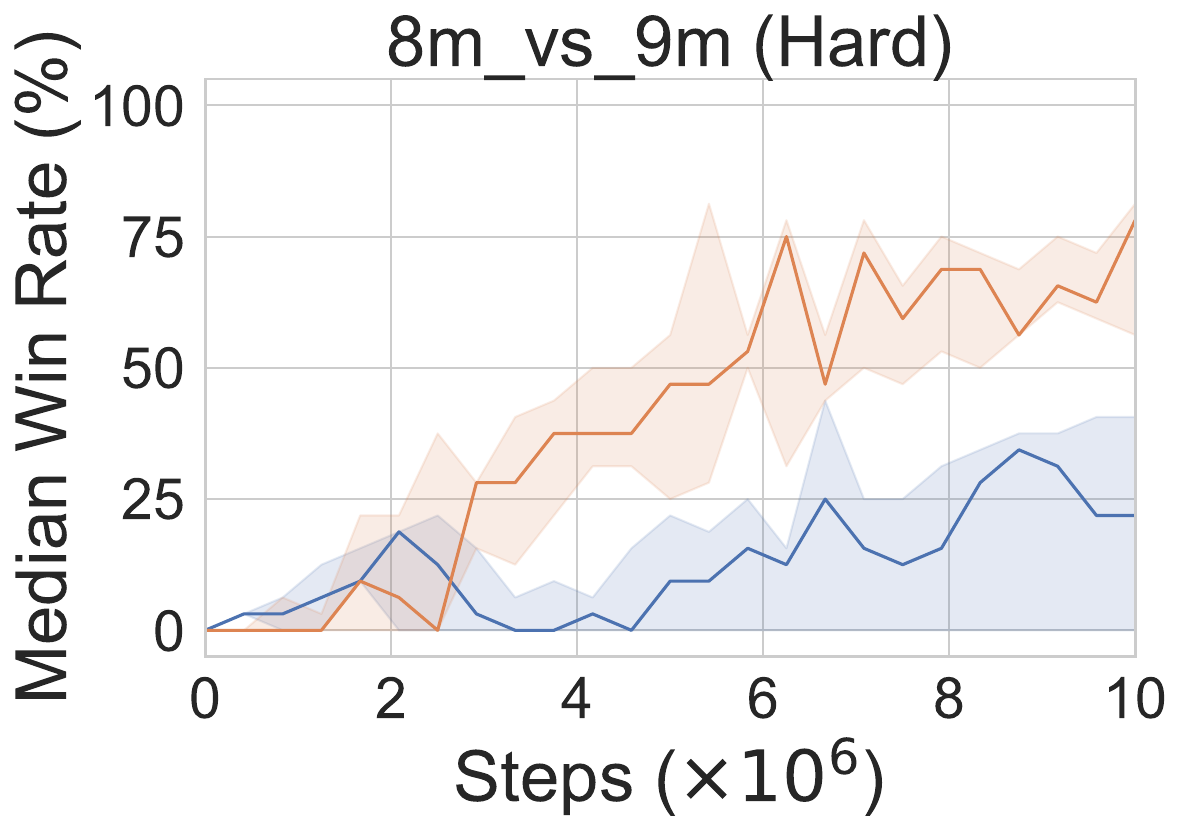}
          \end{subfigure}
          \begin{subfigure}[b]{0.24\linewidth}
            \includegraphics[width=\linewidth]{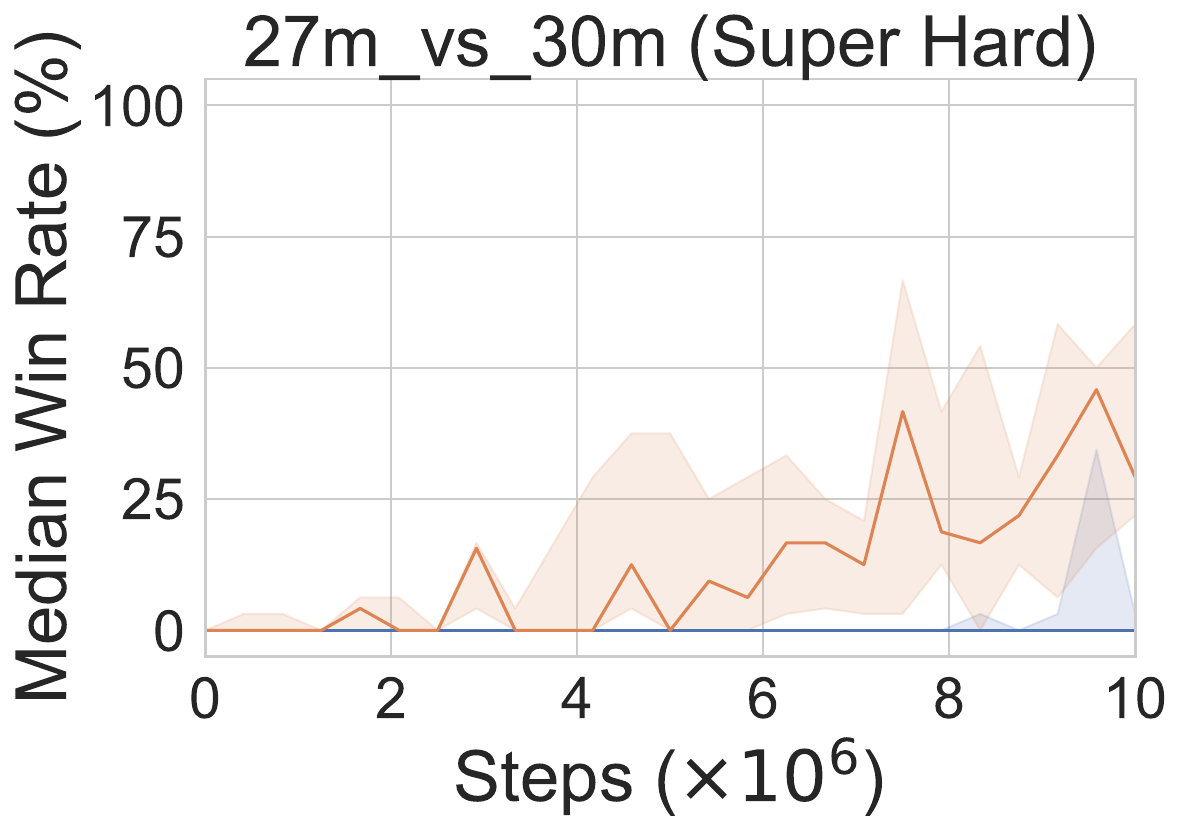}      
          \end{subfigure}

        \begin{subfigure}[b]{0.24\linewidth}
            \includegraphics[width=\linewidth]{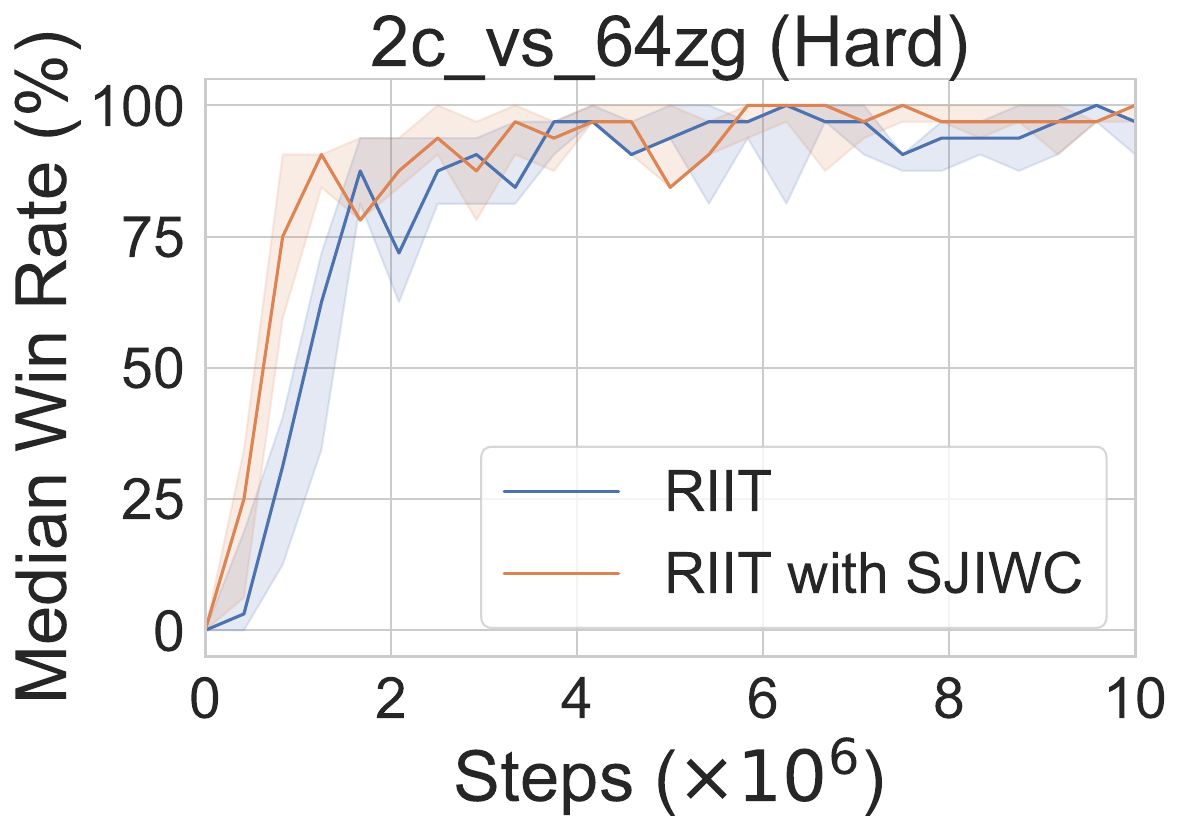}
          \end{subfigure}
          \begin{subfigure}[b]{0.24\linewidth}
            \includegraphics[width=\linewidth]{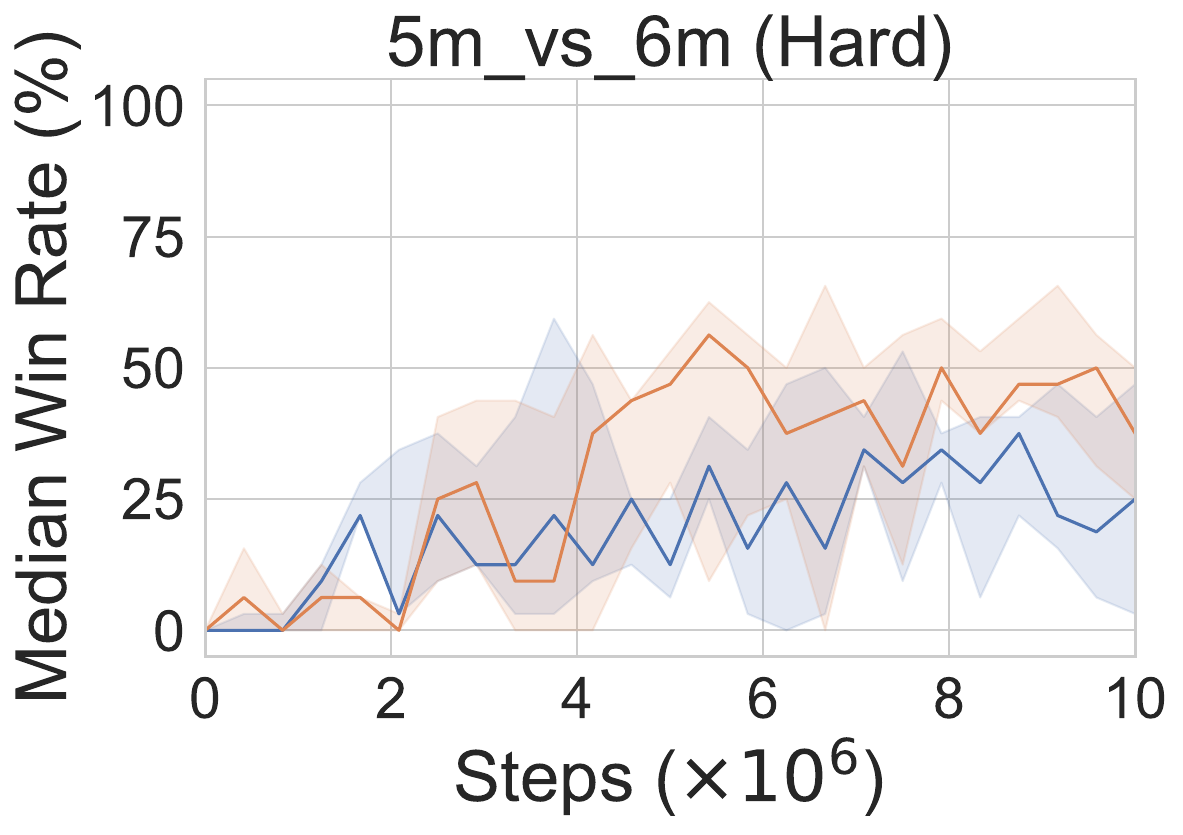}
          \end{subfigure}
            \begin{subfigure}[b]{0.24\linewidth}
            \includegraphics[width=\linewidth]{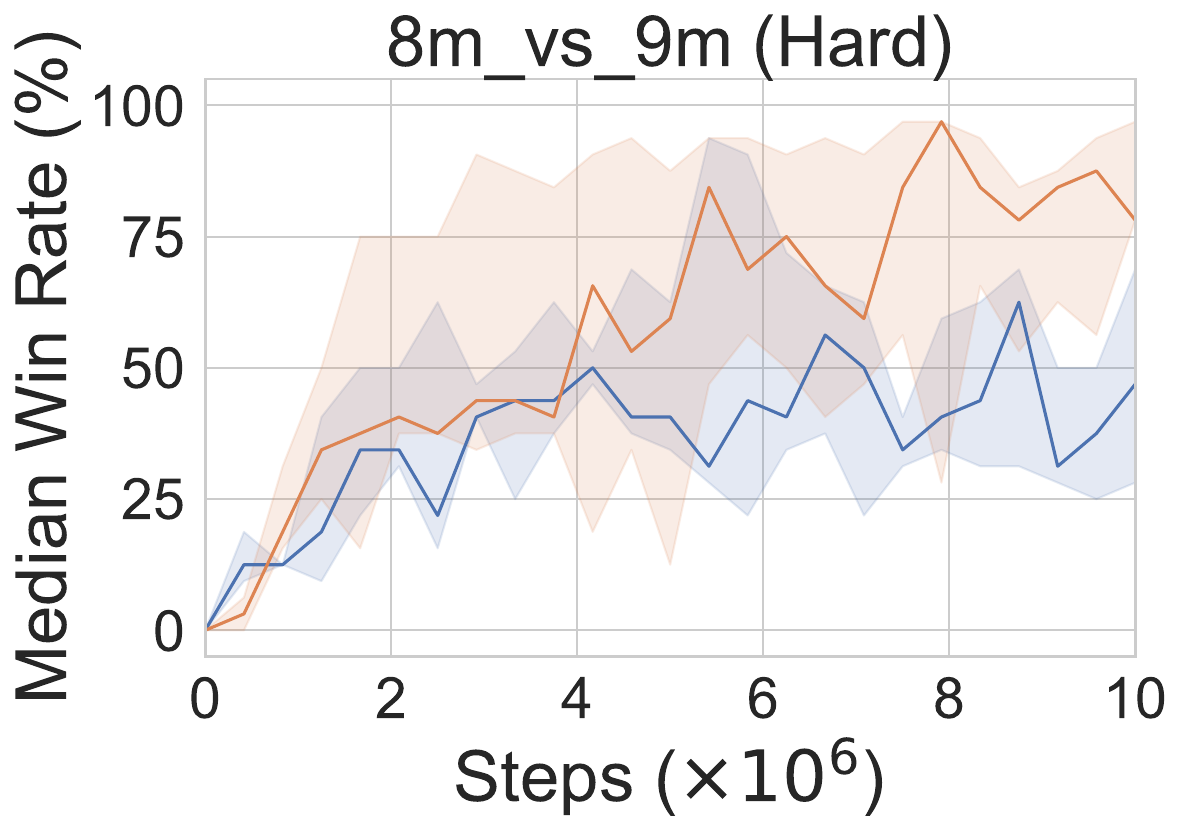}
          \end{subfigure}
          \begin{subfigure}[b]{0.24\linewidth}
            \includegraphics[width=\linewidth]{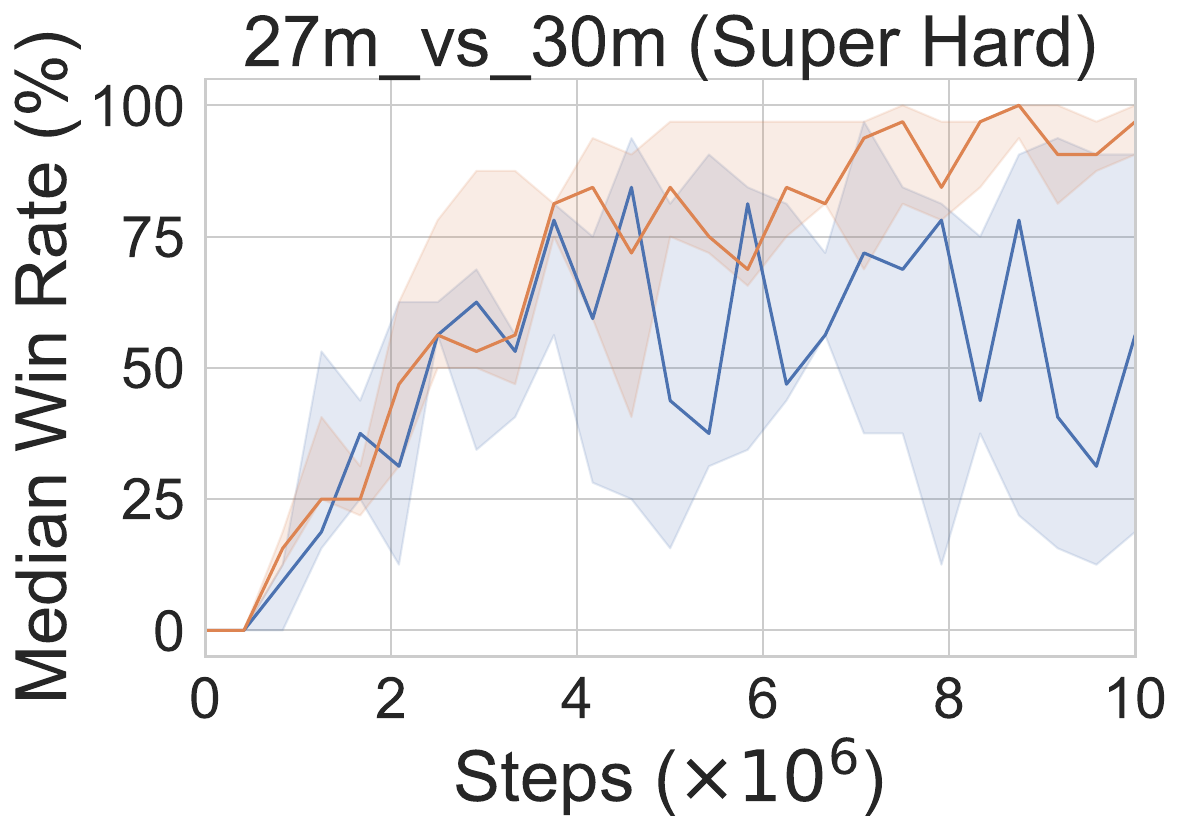}      
          \end{subfigure}

        \begin{subfigure}[b]{0.24\linewidth}
            \includegraphics[width=\linewidth]{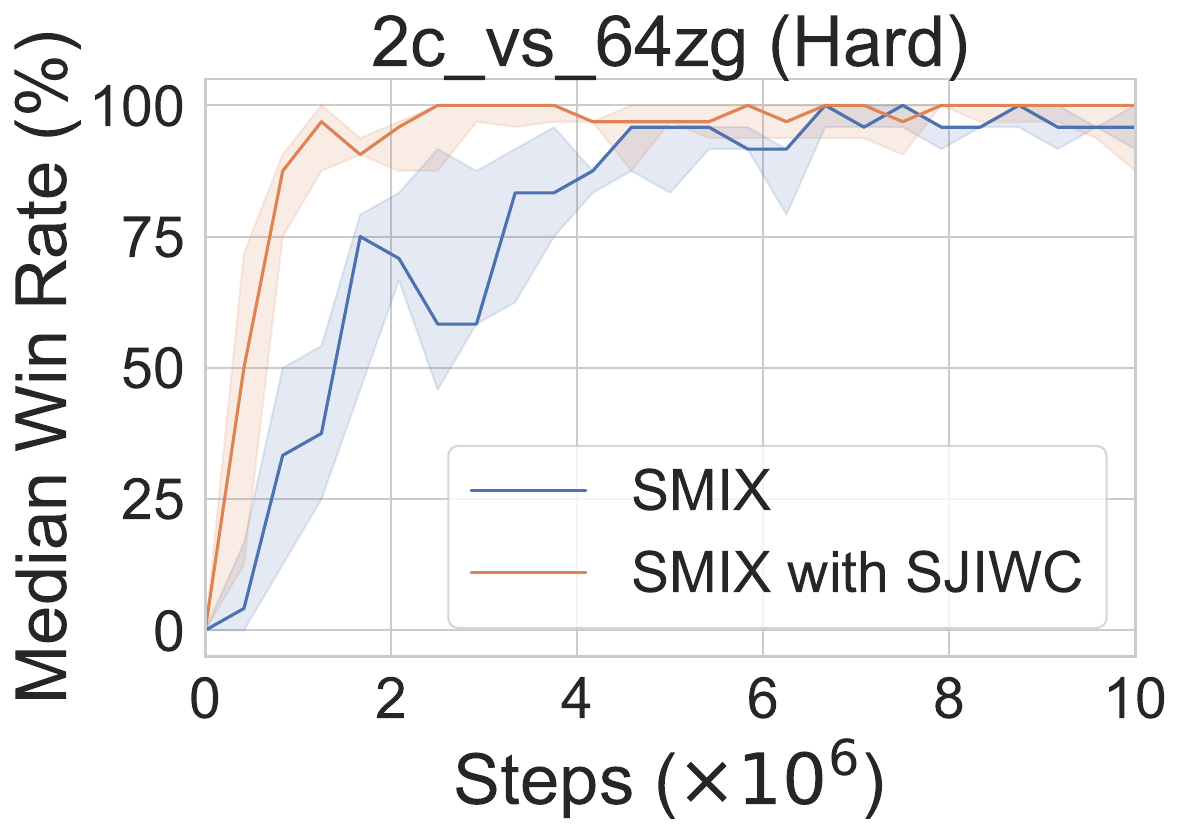}
          \end{subfigure}
          \begin{subfigure}[b]{0.24\linewidth}
            \includegraphics[width=\linewidth]{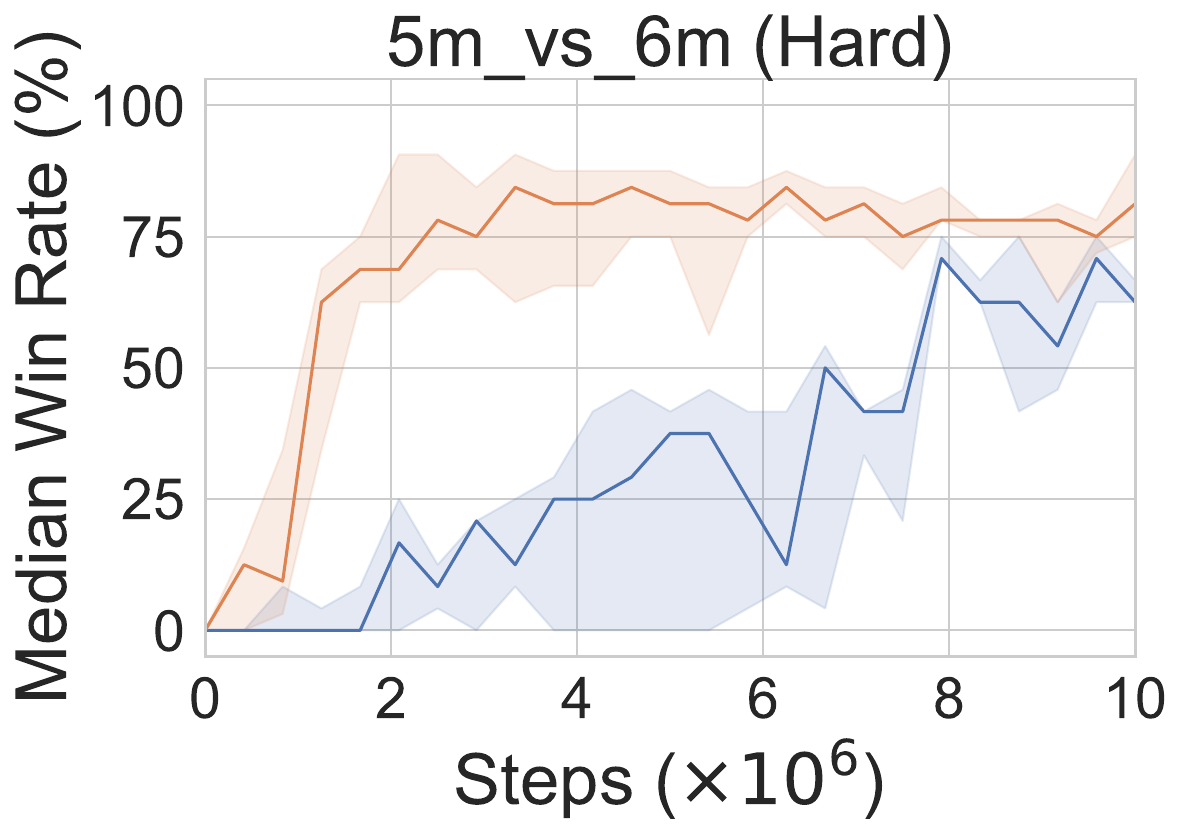}
          \end{subfigure}
            \begin{subfigure}[b]{0.24\linewidth}
            \includegraphics[width=\linewidth]{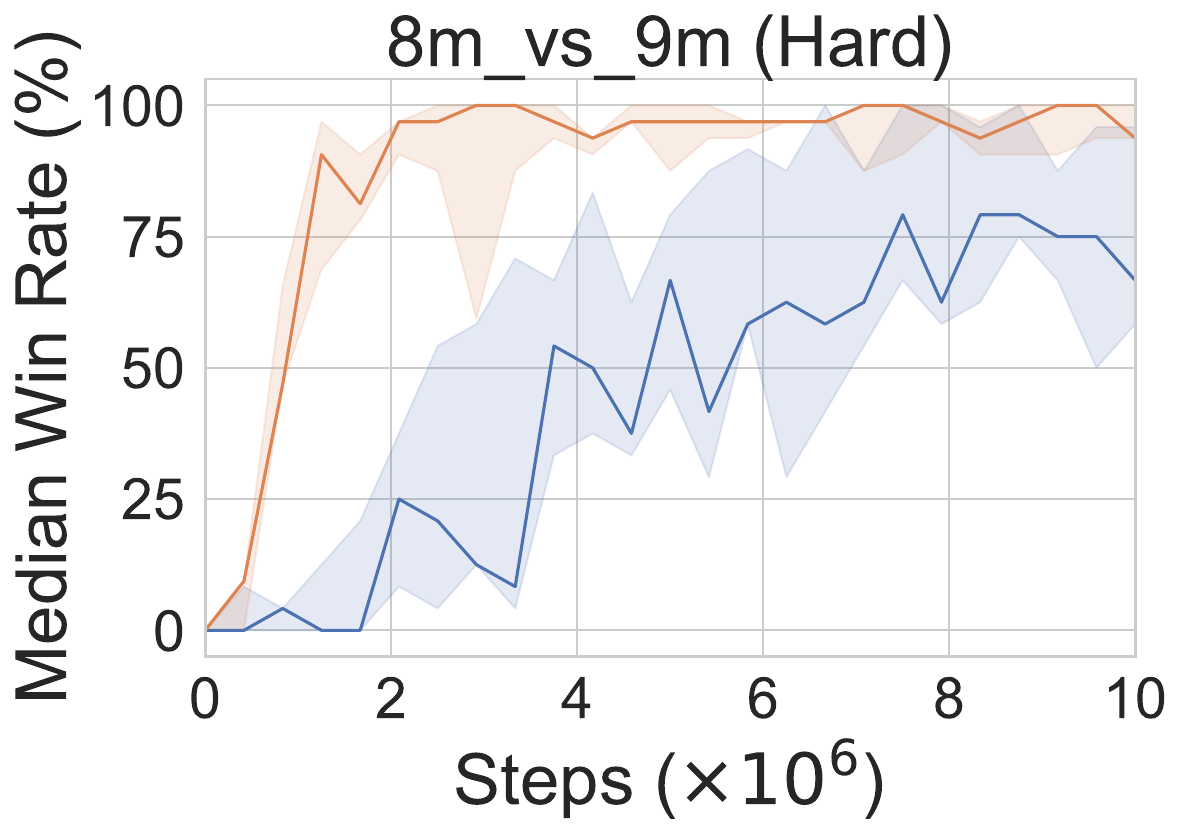}
          \end{subfigure}
          \begin{subfigure}[b]{0.24\linewidth}
            \includegraphics[width=\linewidth]{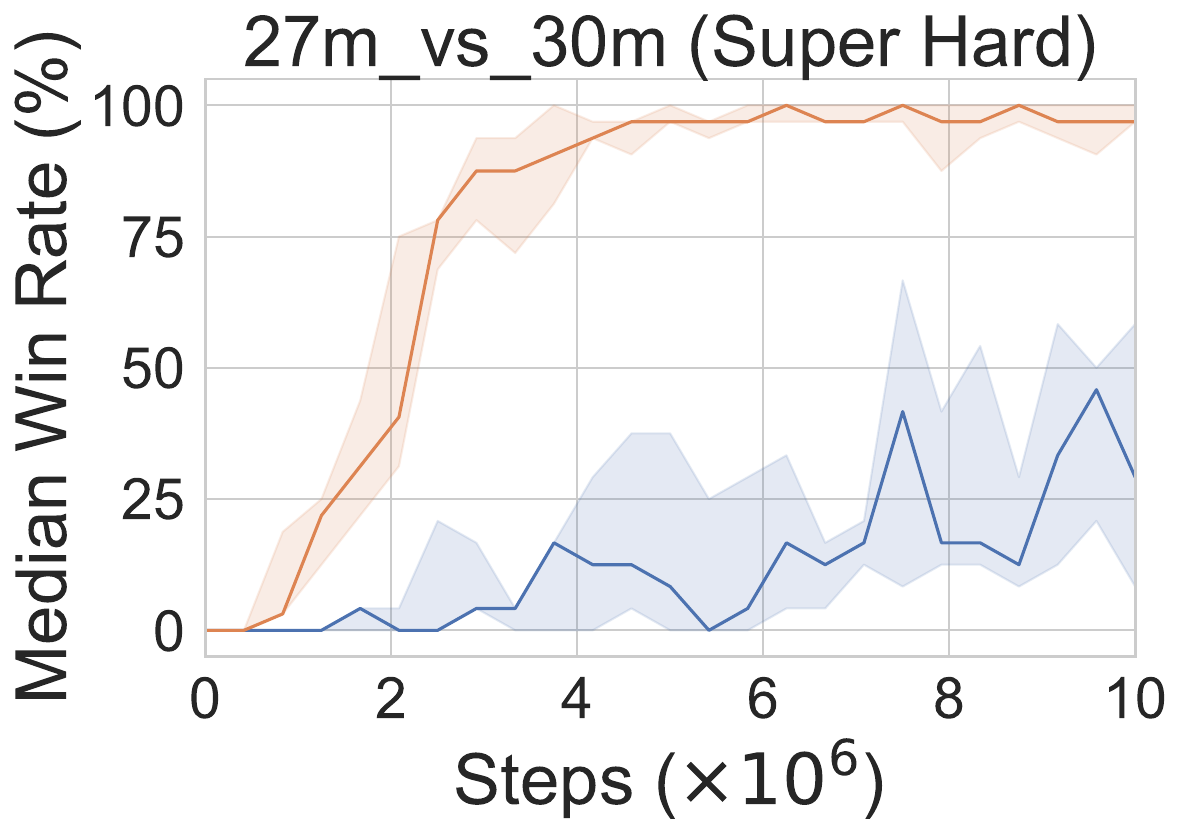}      
          \end{subfigure}

        \begin{subfigure}[b]{0.24\linewidth}
            \includegraphics[width=\linewidth]{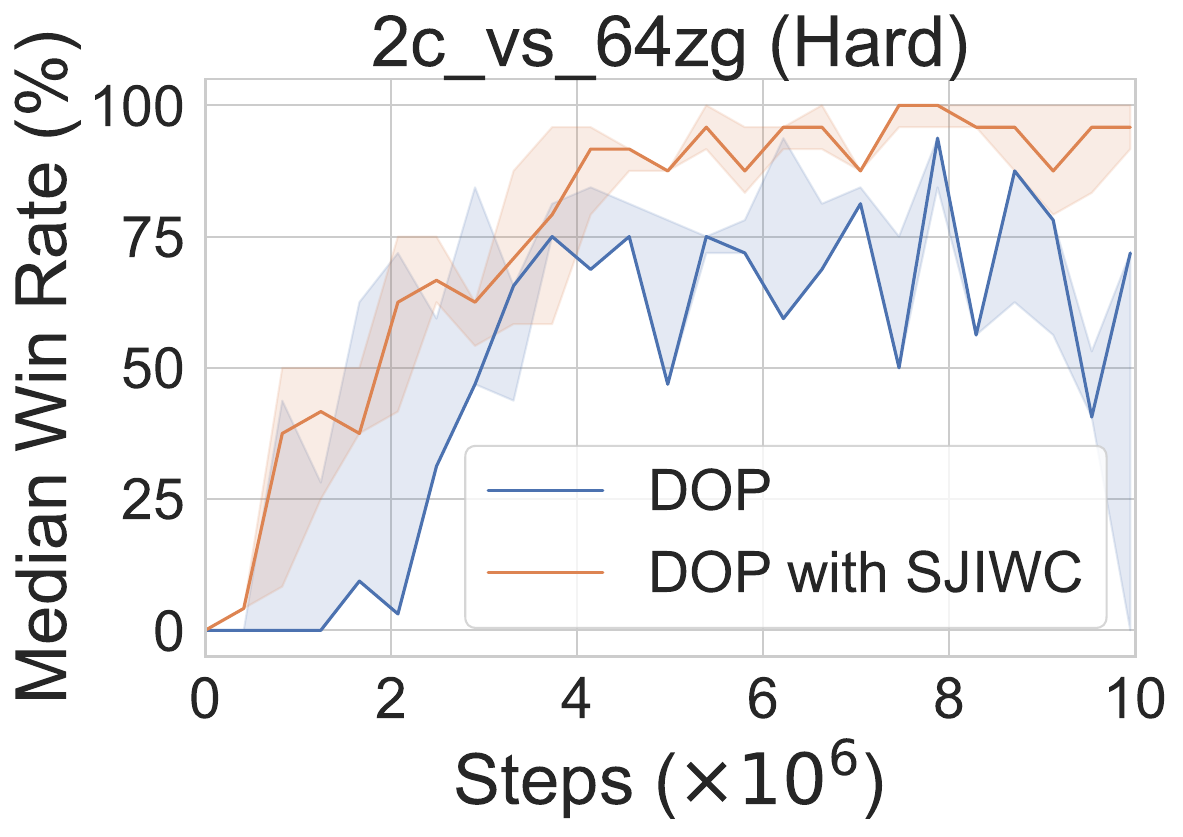}
          \end{subfigure}
          \begin{subfigure}[b]{0.24\linewidth}
            \includegraphics[width=\linewidth]{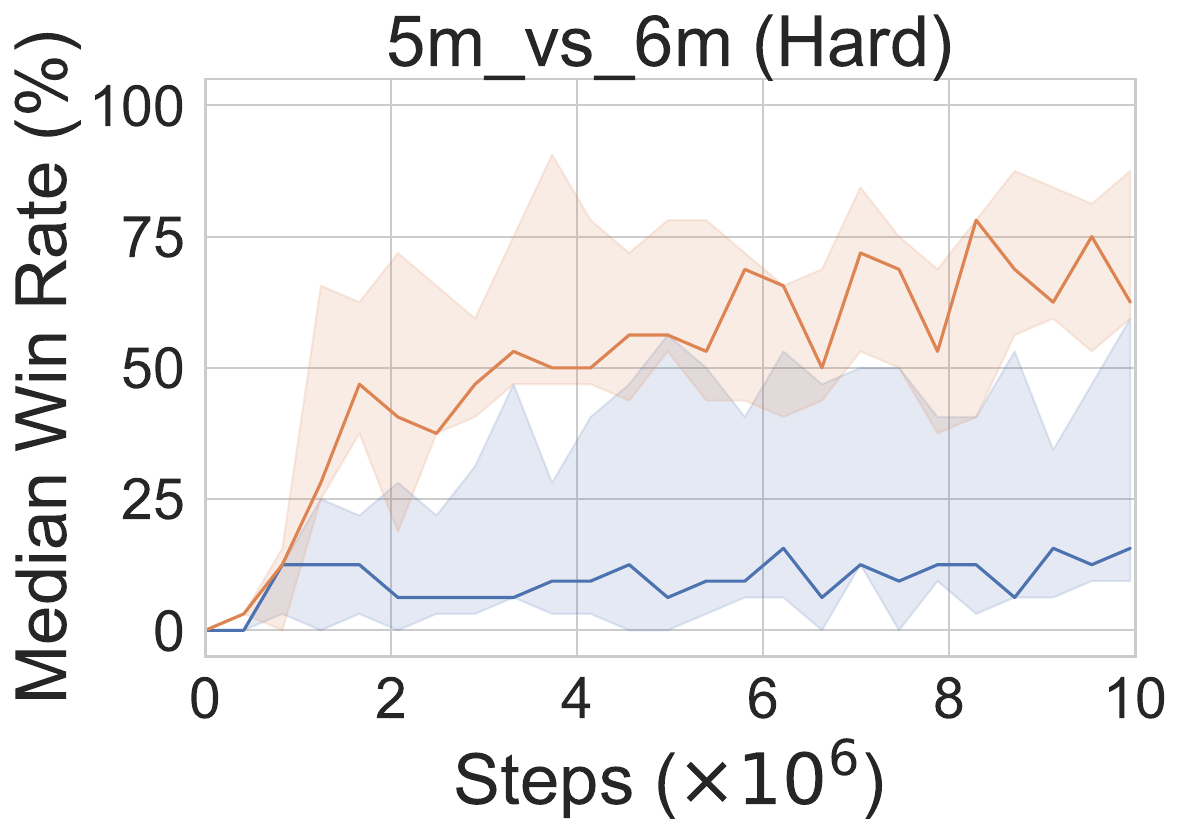}
          \end{subfigure}
            \begin{subfigure}[b]{0.24\linewidth}
            \includegraphics[width=\linewidth]{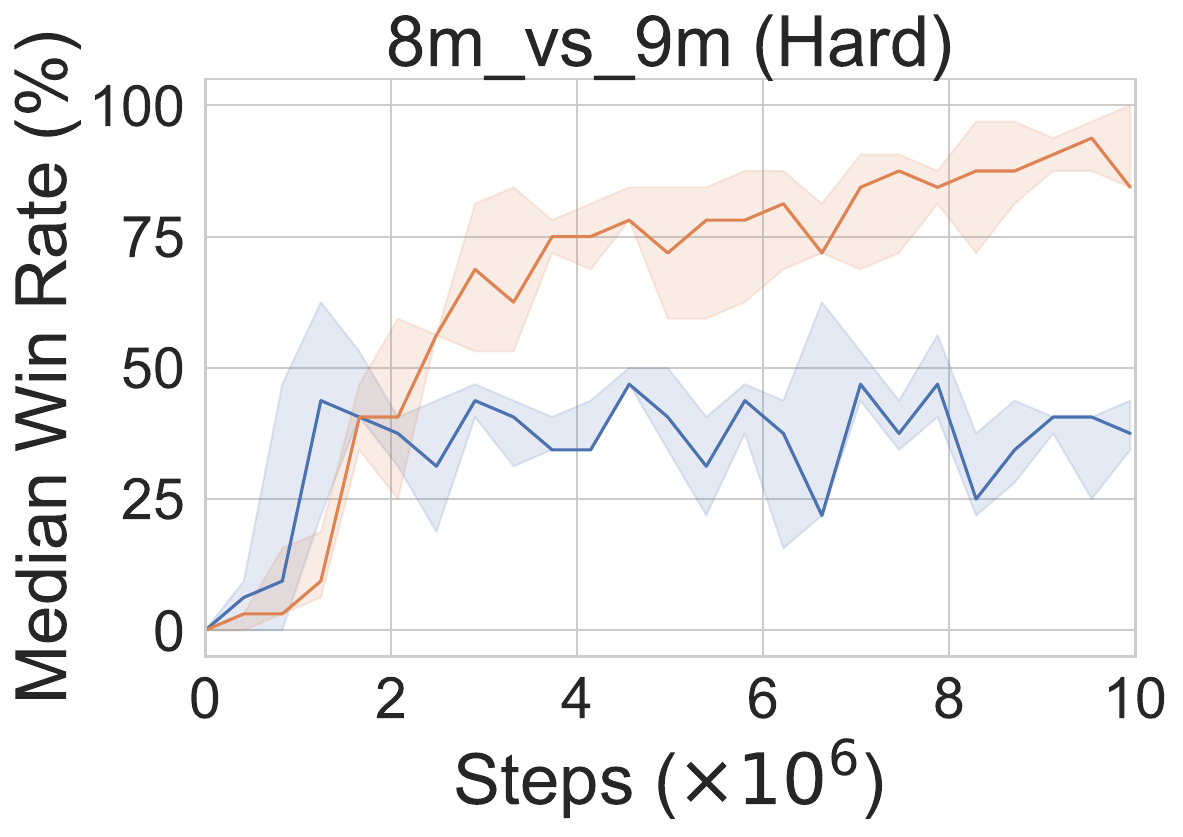}
          \end{subfigure}
          \begin{subfigure}[b]{0.24\linewidth}
            \includegraphics[width=\linewidth]{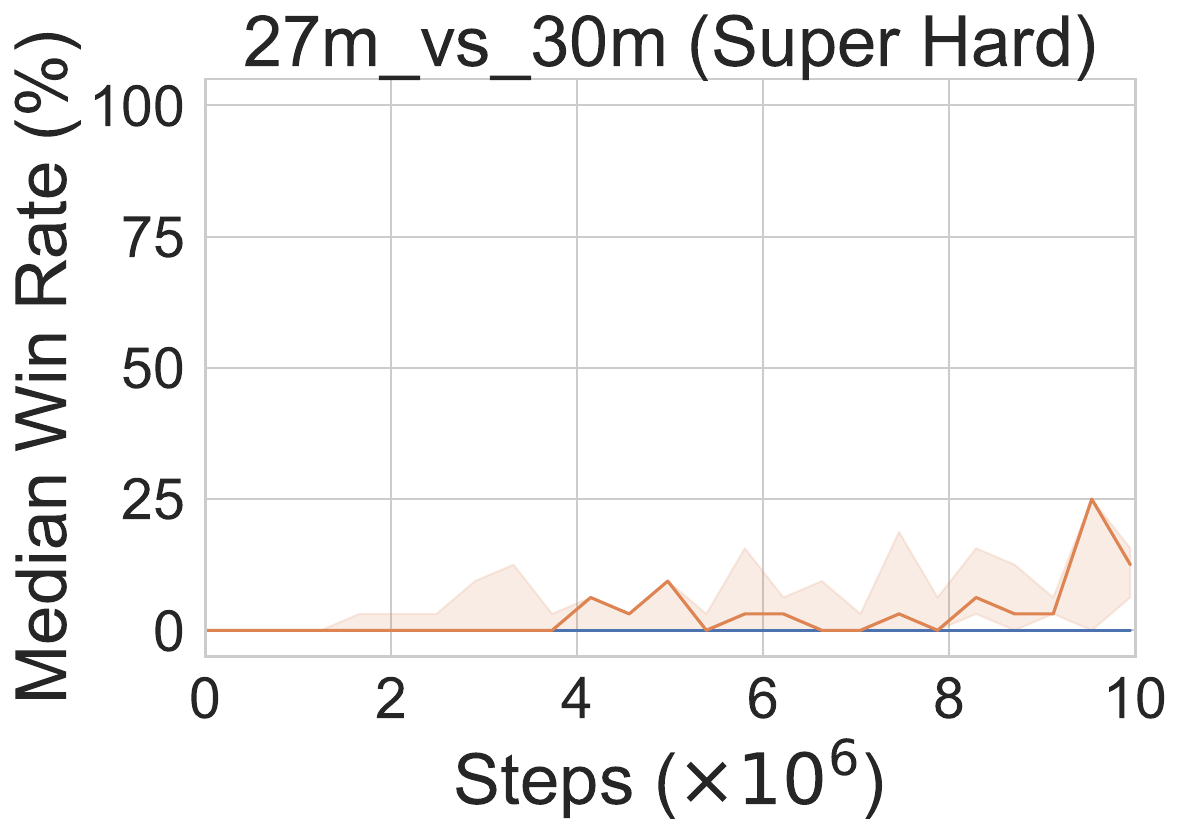}      
          \end{subfigure}
   \caption{Integration of SJIWC into existing MARL methods. Rows show
LICA, RIIT, SMIX($\lambda$), and DOP, respectively, and columns show
the four SMAC scenarios. Curves report median win rate, with shaded
regions indicating the interquartile range.}
      \label{fig:int-sjiwc}
\end{figure*}

To examine whether SJIWC can serve as a general off-policy correction
mechanism, we integrate it into four architecturally different MARL
methods: LICA \citep{10.5555/3495724.3496718}, RIIT \citep{hu2021rethinking}, SMIX($\lambda$) \citep{yao2021smix}, and DOP \citep{wang2020dop}. Each augmented method
is compared with its original version on four SMAC scenarios using
the same interaction budget and experimental settings. As shown in
\cref{fig:int-sjiwc}, SJIWC generally improves learning speed, final
performance, or training stability, although the magnitude of the
benefit depends on the underlying method and task.

On \texttt{5m\_vs\_6m} and \texttt{8m\_vs\_9m}, all four augmented
methods attain higher median win rates than their respective
baselines. The gains are particularly clear for LICA, SMIX($\lambda$),
and DOP, while RIIT also shows improved late-training performance.
On \texttt{2c\_vs\_64zg}, where most methods already approach high
win rates, SJIWC mainly improves early learning or reduces
late-training fluctuations. Results on the Super Hard
\texttt{27m\_vs\_30m} scenario are more method-dependent:
RIIT+SJIWC and SMIX($\lambda$)+SJIWC reach approximately
90--100\% median win rate, whereas LICA+SJIWC makes intermittent
progress and DOP+SJIWC remains near zero. Overall, these results show
that SJIWC can improve multiple existing MARL methods, while its
effectiveness remains influenced by the capability of the underlying
learner.

\section{More Discussions}

\textbf{Conditional Convergence.}
The sampled SJIWC operator preserves
$Q^{\boldsymbol{\pi}}$ as a fixed point. Its contraction depends on
the relationship between the SJIWC trace coefficients and the
target--behavior policy mismatch, as formalized in
\cref{thm:contraction}. Bounded coefficients alone do not guarantee
contraction when they exceed the corresponding importance ratios.

\textbf{Improved Learning Efficiency.}
Compared with Retrace-style hard clipping, SJIWC is expected to improve learning efficiency by avoiding abrupt truncation of high joint importance ratios and preserving their relative ordering. As a result, the critic receives more informative multi-step learning signals while maintaining bounded correction weights, which can accelerate empirical convergence.

\textbf{Extension of SJIWC to Continuous Action Domains.} The proposed SJIWC framework naturally extends to continuous action spaces, provided that both the target and behavior policies admit well-defined probability density functions. The importance ratios can be computed using density ratios, and the smooth clipping mechanism ensures that the joint importance weights remain bounded. The same fixed-point and conditional-contraction analysis applies
when probability masses are replaced by policy densities, provided
the required density ratios and contraction condition are well
defined. In practice, expectations over actions can be approximated via sampling, and log-density formulations can be used for numerical stability. Notably, the proposed smooth clipping is particularly well-suited for continuous action settings, where importance ratios can become extremely large due to sharp policy distributions. The exponential transformation provides a natural and stable way to control such ratios.

\section{Joint-Ratio Degeneration and Multi-Step Trace Attenuation}
\label{sec:sjiwc-mechanism}

This appendix supports the motivation in Section~4 by examining
why applying Retrace directly to joint actions can weaken
multi-step corrections in MARL. We study how increasing team
size affects joint importance ratios and trace weights, then
compare Joint Retrace with SJIWC to examine the trade-off
between trace retention and TD-target variance.

\paragraph{Controlled setting.}
We use a controlled repeated multi-agent bandit with
$N\in\{2,4,8,16,32,64\}$ binary-action agents.
Each agent has fixed behavior policy $\beta_i=(0.5,0.5)$
and target policy $\pi_i=(0.5+\epsilon,0.5-\epsilon)$,
where $\epsilon=0.2$. Both joint policies factorize across
agents, so each agent's policy mismatch remains unchanged
as the team grows.

At time $t$, all agents receive the shared reward
$r_t=K_t/N$, where $K_t$ counts agents selecting the first
action. The only state variable is time, which advances
deterministically from $t=0$ to $T=20$. The process
terminates after reward $r_T$. Future joint actions are
sampled independently from $\beta$, giving independent
counts $K_t\sim\operatorname{Binomial}(N,0.5)$.
For the TD-target variance comparison, we fix $K_0=N/2$.

For a joint action with count $K$, the importance ratio is
\begin{equation}
\rho(K)
=
\prod_{i=1}^{N}\frac{\pi_i(a^i)}{\beta_i(a^i)}
=
(1+2\epsilon)^K(1-2\epsilon)^{N-K}.
\label{eq:sjiwc-diagnostic-ratio}
\end{equation}
The ratio distribution matches the binomial
importance-sampling model of \citet{chatterjee2018sample}.
We compute ratio statistics and trace weights using exact
binomial probabilities, and target variances using exact
moment recursions. No policy or critic training is involved.

\begin{figure*}[t]
  \centering
  \begin{subfigure}[t]{0.32\textwidth}
    \centering
    \includegraphics[
      width=\linewidth,height=0.65\linewidth,keepaspectratio
    ]{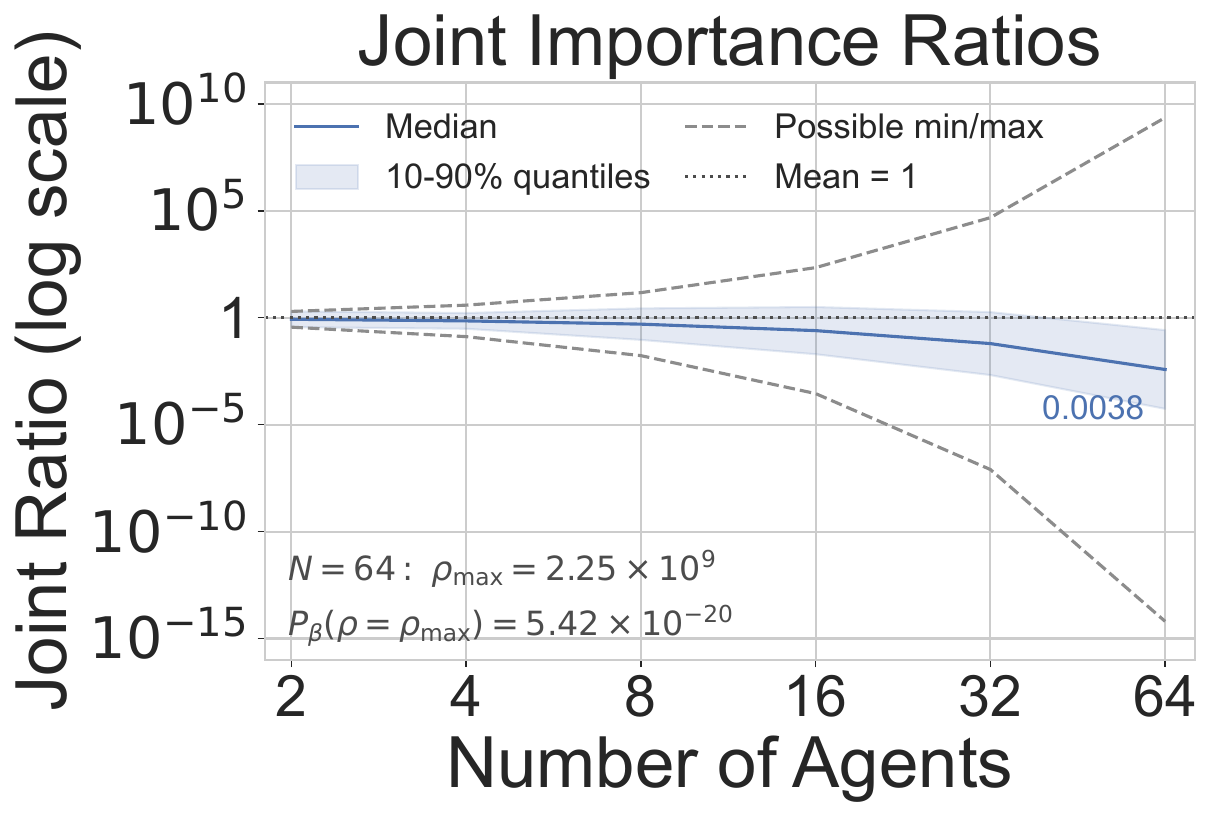}
    \caption{Joint-ratio distribution.}
    \label{fig:sjiwc-ratios}
  \end{subfigure}\hfill
  \begin{subfigure}[t]{0.32\textwidth}
    \centering
    \includegraphics[
      width=\linewidth,height=0.65\linewidth,keepaspectratio
    ]{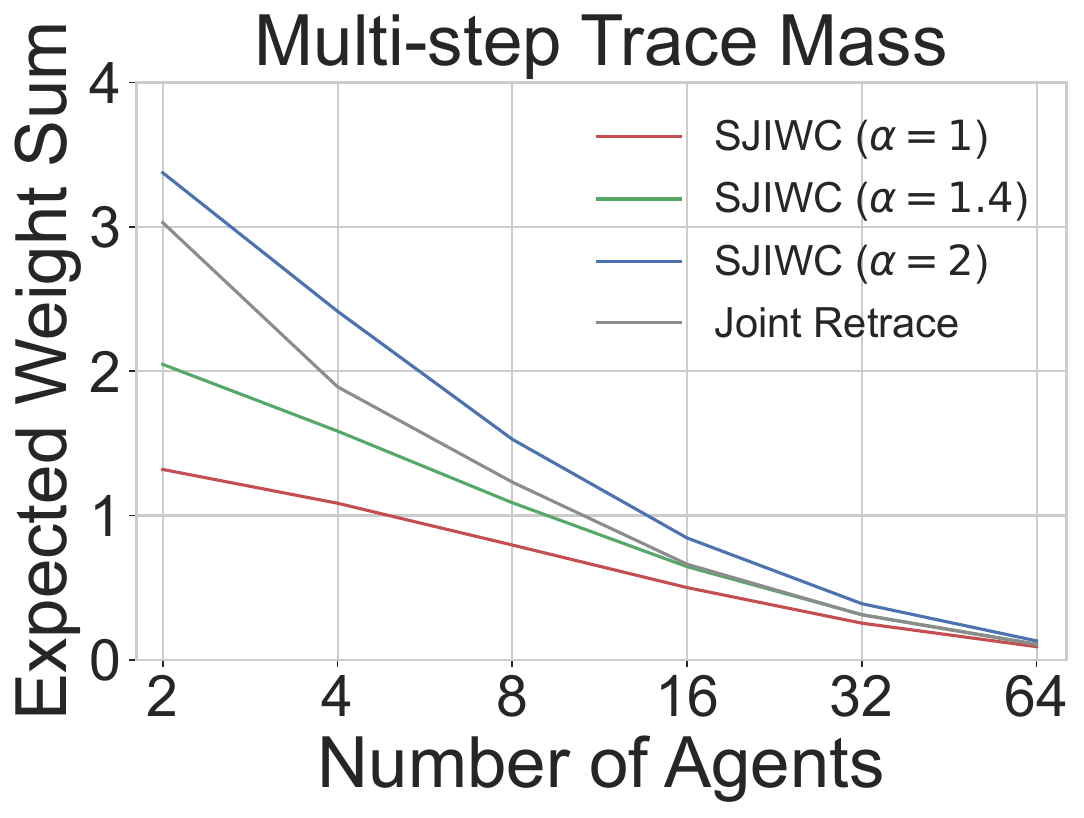}
    \caption{Multi-step trace mass.}
    \label{fig:sjiwc-trace}
  \end{subfigure}\hfill
  \begin{subfigure}[t]{0.32\textwidth}
    \centering
    \includegraphics[
      width=\linewidth,height=0.65\linewidth,keepaspectratio
    ]{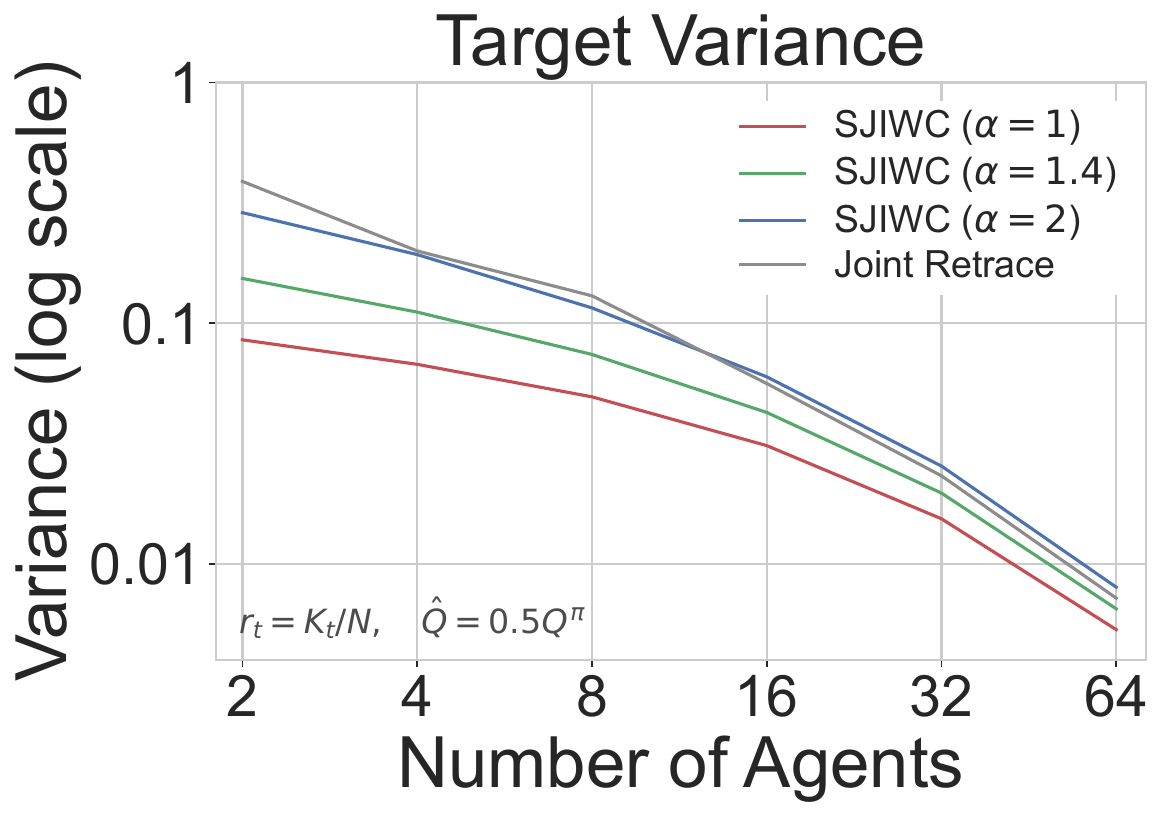}
    \caption{TD-target variance.}
    \label{fig:sjiwc-target-variance}
  \end{subfigure}
  \Description{Three panels show joint importance ratios,
  expected discounted trace weights, and conditional TD-target
  variance as team size increases. Typical ratios and trace
  weights decrease. SJIWC with alpha two retains more trace
  weight than Joint Retrace, but does not always reduce
  target variance.}
  \caption{Controlled analysis with fixed policies
  $\beta_i=(0.5,0.5)$ and $\pi_i=(0.7,0.3)$.
  (a) Shading shows the exact 10th--90th percentiles under
  $\beta$; dashed curves show support bounds, and the dotted
  line shows the mean.
  (b) Expected discounted weight on future TD corrections
  over $T=20$ steps, with $\lambda=1$ and $\gamma=0.99$.
  (c) Conditional target variance with reward $r_t=K_t/N$,
  frozen critic $\hat Q=0.5Q^\pi$, and fixed $K_0=N/2$.}
  \label{fig:sjiwc-mechanism-diagnostics}
\end{figure*}

\paragraph{Joint-ratio degeneration.}
Figure~\ref{fig:sjiwc-ratios} shows typical joint ratios
shrinking as the team grows. Although
$\mathbb{E}_{\beta}[\rho]=1$, the expected log ratio satisfies
\[
\mathbb{E}_{\beta}[\log\rho]
=
-N D_{\mathrm{KL}}(\beta_i\Vert\pi_i).
\]
At $N=64$, the median ratio is $3.78\times10^{-3}$.
The maximum ratio is $2.25\times10^9$, but occurs with
probability $2^{-64}\approx5.42\times10^{-20}$.
Thus, rare large ratios sustain the unit mean while most
replayed joint actions receive small weights. This effect
comes from multiplying individual policy ratios; it is
not caused by Retrace's clipping.

\paragraph{Multi-step trace attenuation.}
We independently sample joint actions from $\beta$ at each
future timestep and compare the continuation coefficients
of Joint Retrace~\cite{munos2016safe} and SJIWC:
\begin{equation}
\begin{aligned}
c_t^{\mathrm{J}}&=\lambda\min\{1,\rho_t\},\\
c_t^{\mathrm{S}}&=\lambda\bigl(1-\exp(-\alpha\rho_t)\bigr).
\end{aligned}
\label{eq:sjiwc-diagnostic-coefficients}
\end{equation}
We use $\lambda=1$, $\gamma=0.99$, $T=20$, and
$\alpha\in\{1,1.4,2\}$.
For each method, define $\eta_0=1$ and
$\eta_t=\prod_{j=1}^{t}c_j$.
We measure the expected total discounted weight on future
TD corrections:
\begin{equation}
M_T(N)
=
\mathbb{E}_{\beta}
\left[\sum_{t=1}^{T}\gamma^t\eta_t\right]
=
\sum_{t=1}^{T}
\bigl(\gamma\mathbb{E}_{\beta}[c]\bigr)^t.
\label{eq:sjiwc-diagnostic-mass}
\end{equation}
The second equality follows from independence across
timesteps. Larger values mean more weight on future
corrections; the fixed initial weight is excluded.

Figure~\ref{fig:sjiwc-trace} shows decreasing trace mass
for all methods as $N$ increases. Joint Retrace retains
small joint ratios as continuation coefficients, whose
repeated multiplication weakens distant corrections.
SJIWC with $\alpha=2$ retains more trace mass at every
tested team size: $1.528$ versus $1.231$ at $N=8$, and
$0.1317$ versus $0.1065$ at $N=64$.
However, $\alpha=1$ retains less mass throughout, while
$\alpha=1.4$ exceeds Joint Retrace only at $N=32,64$.
These results show that coefficient strength affects trace
retention. They do not show that SJIWC removes attenuation
or isolate a benefit of smoothness at matched coefficient
magnitude.

\paragraph{TD-target variance.}
Using the repeated bandit defined above, we compare
multi-step target variance conditional on $K_0=N/2$.
The true target-policy action value is
\[
Q^\pi(t,k)
=
\frac{k}{N}
+
(0.5+\epsilon)\sum_{\ell=1}^{T-t}\gamma^\ell.
\]
All methods use the same frozen critic $\hat Q=0.5Q^\pi$,
which introduces a controlled estimation error.
With the exact bootstrap
$\hat V_{t+1}=\mathbb{E}_{\pi}[\hat Q(t+1,K)]$
and $\hat V_{T+1}=0$, define
\begin{equation}
\begin{aligned}
\delta_t&=r_t+\gamma\hat V_{t+1}-\hat Q(t,K_t),\\
G_0&=\hat Q(0,K_0)+\sum_{t=0}^{T}\gamma^t\eta_t\delta_t.
\end{aligned}
\label{eq:sjiwc-diagnostic-target}
\end{equation}
We compute $\operatorname{Var}_{\beta}(G_0\mid K_0=N/2)$,
retaining the dependence between $c_t$ and $\delta_t$.
The exact bootstrap isolates randomness from replayed
actions and trace coefficients; it excludes the additional
randomness of sampled target-policy bootstrapping.

Figure~\ref{fig:sjiwc-target-variance} shows lower variance
for SJIWC with $\alpha=1$ and $1.4$ at every tested $N$.
With $\alpha=2$, variance is lower at $N=2,4,8$ but
slightly higher at $N=16,32,64$.
At $N=8$, it is $0.1157$ versus $0.1299$ for Joint Retrace;
at $N=64$, it is $0.008017$ versus $0.007222$.
Greater trace retention therefore does not always reduce
target variance, and lower variance alone does not establish
greater target accuracy.

\paragraph{Implications.}
The analysis identifies a potential limitation of Joint
Retrace: individual policy mismatches accumulate across
agents, producing small typical joint ratios that can
strongly attenuate multi-step corrections.
The SJIWC comparison shows that adjusting $\alpha$ can
increase retained correction weight, with a possible
increase in target variance. This motivates controlling
coefficient strength in the proposed method.
The findings concern trace behavior under fixed policies;
learning-performance gains are evaluated in the main
benchmark experiments.

\section{Experimental hyperparameters}

\begingroup
\small
\setlength{\tabcolsep}{6pt}
\renewcommand{\arraystretch}{1.0}

\begin{table}[!htbp]
\centering
\begin{tabular}{cc}
\toprule
Discrete-action hyperparameters & Value \\
\midrule
Optimizer & Adam \\
Learning rate & $1.25\times10^{-3}$ \\
Adam $\epsilon$ & $10^{-8}$ \\
Gradient clip norm & 10 \\
Batch size & 128 episodes \\
Replay size & 5,000 episodes \\
Mixer / hypernetwork width & 32 / 64 \\
Target update interval & 200 episodes \\
Policy & Boltzmann (standardized Q-values) \\
Temperature $\rho_0\rightarrow\rho_{\min}$ & $1.0\rightarrow0.1$ \\
Temperature annealing & Linear, $10^5$ environment steps \\
Fixed $\alpha$ & $1.4$ \\
Joint log-ratio limits & $[-20,20]$ \\
Environment workers & 8 \\
Evaluation interval & 10,000 environment steps \\
Evaluation episodes / policy & 32 / greedy \\
Full training budget & 10,000,000 environment steps \\
\bottomrule
\end{tabular}
\caption{Discrete-action hyperparameters.}
\label{tab:smac-policy-settings}
\end{table}

\begin{table}[!htbp]
\centering
\begin{tabular}{cc}
\toprule
Adaptive-$\alpha$ hyperparameters & Value \\
\midrule
Calibration unit & Each replayed episode \\
Range $[\alpha_{\min},\alpha_{\max}]$ & $[1,2]$ \\
Excess budget $\epsilon_{\mathrm{safe}}$ & $0.01$ \\
Denominator offset $\varepsilon$ & $10^{-8}$ \\
Bisection iterations & 16 \\
Reference coefficient & $\min(1,R_t)$ \\
Joint log-ratio limits & $[-30,20]$ \\
\bottomrule
\end{tabular}
\caption{Soft Safe-Max parameters for adaptive $\alpha$.}
\label{tab:adaptive-alpha-settings}
\end{table}

\begin{table}[!htbp]
\centering
\begin{tabular}{cc}
\toprule
Continuous-action hyperparameters & Value \\
\midrule
Optimizer & Adam \\
Actor / critic learning rate & $10^{-3}$ / $10^{-3}$ \\
Adam $\epsilon$ & $0.01$ \\
Gradient clip norm & $0.5$ \\
Batch size & 32 segments \\
Replay size & 25,000 transitions \\
Mixer / hypernetwork width & 64 / 64 \\
Segment length / replay warmup & 20 / 1,000 transitions \\
Target update & $\tau=0.001$ per learner step \\
Collection policy & Squashed diagonal Gaussian \\
Policy standard deviation $\sigma_{\mathrm G}$ & $0.2$ \\
Fixed $\alpha$ & $1.0$ \\
Actor update & Deterministic mean \\
Actor / critic updates per learner step & 1 / 2 \\
Pre-squash mean penalty & $10^{-4}$ \\
Environment workers & 1 \\
Evaluation interval & 20,000 transitions \\
Evaluation episodes / policy & 10 / deterministic mean \\
Training budget & 2,000,000 transitions \\
\bottomrule
\end{tabular}
\caption{Continuous-action hyperparameters.}
\label{tab:continuous-policy-settings}
\end{table}

\endgroup

\end{document}